\documentclass[10pt,a4paper,twocolumn]{article}
\usepackage[margin=20mm,columnsep=6mm]{geometry}
\usepackage[T1]{fontenc}
\usepackage{tgtermes}

\usepackage{amsmath,amssymb,float,graphicx,booktabs,tabularx,adjustbox,caption,enumitem,xcolor,hyperref,placeins}
\hypersetup{colorlinks=true,linkcolor=blue!50!black,citecolor=blue!50!black,urlcolor=blue!50!black}
\setlist{nosep,leftmargin=*}
\title{\LARGE Contrastive Representation Learning and Semantic State Substitution for Improved Out-of-Sample Performance and Explainability in Portfolio Reinforcement Learning}
\author{Junhyeok Ha\textsuperscript{*}, Dongil Kim, Bogun Kim, Myeonghyeon Son, Byoungha Han\\\normalsize Graduate School of Computing, Yonsei University\\\small \textsuperscript{*}First and corresponding author: \href{mailto:junhyeok9508@yonsei.ac.kr}{junhyeok9508@yonsei.ac.kr}}
\date{\vspace{-24pt}}
\begin{document}
\maketitle
\section*{Abstract}

Reinforcement learning policies are optimized from finite experience, making reliable and consistent inference difficult in poorly covered states. We propose a novel inference framework combining contrastive representation learning with semantic state substitution and evaluate it on portfolio allocation.

We introduce an inference-oriented representation learning framework that jointly aligns semantic similarity, latent-space geometry, and the reuse of training experience. We introduce a dual encoder for macroeconomic states and macroeconomically conditioned asset states. CORT-based contrastive learning brings semantically similar states closer and separates dissimilar states. At inference, the same similarity functions select eligible training states as substitute inputs, enabling stable reuse without policy retraining.

In portfolio allocation experiments over 2020--2026 with 12 policy seeds, our framework improves cumulative return by 36.26\%, Sharpe by 21.15\%, and Sortino by 21.90\%, and reduces maximum drawdown (MDD) by 7.72\% relative to Soft Actor-Critic with contrastively trained encoders alone. The interaction between contrastive learning and retrieval is significant for Sharpe, Sortino, and MDD after multiple-testing correction. Contrastive learning reduces mean normalized input distance by 15.17\% and mean endpoint action total variation (TV) by 6.14\%. At an asset similarity floor of 0.85, replacing only economic representations reduces cross-seed action TV by 42.0\% on substitution days with fixed holdings. An additional evaluation over 2025--2026 shows improved mean performance and reduced cross-seed performance dispersion.

Our method also provides reference-grounded explanations through the training states actually used for inference, their selection criteria, and the resulting action changes. These results establish the value of designing representations for stable and interpretable reuse of training experience at inference time.

\section{Introduction}

Reinforcement learning policies are optimized from finite training experience. Generalization to states poorly represented during training remains a central problem \cite{ref1}, particularly when the environment and relationships among state variables evolve. We address this problem at inference time by selectively reusing semantically similar training states.

The effectiveness of state substitution depends on both the semantic relevance of the reference and its geometry in the policy input space. We propose to design these two properties jointly: contrastive learning encodes semantic similarity in latent distances, and the same similarity functions retrieve training states for substitution. Our central premise is that representation learning should be designed not only for policy optimization, but also for the stable and interpretable reuse of training experience at inference time.

We evaluate this framework on portfolio allocation. Our dual encoder represents macroeconomic conditions and asset dynamics conditioned on those conditions. We use CORT-based similarity for both contrastive learning and retrieval.

Our main contributions are as follows.

\textbf{(1) Dual-encoder architecture with contrastive representation learning.} We introduce a dual encoder for macroeconomic states and macroeconomically conditioned asset states. The resulting representation reflects semantic similarity, and our experiments demonstrate reduced policy input distances and mean action changes during substitution.

\textbf{(2) Semantic state retrieval and substitution.} We couple representation learning and inference through shared semantic similarity functions, improve out-of-sample performance without policy retraining, and establish significant interactions between contrastive learning and retrieval.

\textbf{(3) Decision consistency and reference-grounded explainability.} We demonstrate that reusing training states reduces action disagreement across policy seeds. The actual reference states, selection criteria, action changes, and temporal continuity of references provide a basis for interpreting decisions and market regimes.

\section{Related Work}

\textbf{Reinforcement learning for portfolio allocation.} Portfolio allocation has evolved from mean--variance optimization based on expected returns and covariance \cite{ref13} to direct policy learning from market observations. Moody and Saffell \cite{ref14} proposed reinforcement learning with transaction costs and risk-adjusted performance objectives. Jiang et al.\ \cite{ref10} developed a deep reinforcement learning framework that uses asset price histories and previous portfolio weights. Whereas these studies focus on learning investment policies, we study how to improve the out-of-sample inference of a trained policy.

\textbf{Representation learning for market states.} Xu et al.\ \cite{ref11} used temporal and asset-wise attention based on the Transformer \cite{ref2} to model asset dynamics and cross-asset relations. Wang et al.\ \cite{ref12} proposed DeepTrader, which models cross-asset relations with graph convolution and adjusts allocation through a separate market-state network. We instead incorporate information from a pretrained macroeconomic encoder directly into the asset encoder via cross-attention, thereby conditioning the asset representation on macroeconomic context.

\textbf{Contrastive representation learning for reinforcement learning.} Yarats et al.\ \cite{ref15} combined reconstruction and value estimation losses to learn state representations. Laskin et al.\ \cite{ref16} proposed CURL, which improves sample efficiency by contrasting augmented views of observations. We use distance-based contrastive learning \cite{ref3} and CORT \cite{ref4} to encode semantic relationships between distinct observed states in latent distances. By sharing the similarity functions between contrastive learning and retrieval, we train representations not only for policy learning but also for state substitution at inference time.

\textbf{Retrieval-based reinforcement learning.} Goyal et al.\ \cite{ref6} proposed retrieval-augmented reinforcement learning, using attention to combine retrieved experience with the current observation for value estimation. Humphreys et al.\ \cite{ref17} combined information from similar historical Go positions, subsequent moves, and game outcomes with the current position to improve predictions. In contrast to augmenting the current observation, we replace the input of a frozen policy with a semantically similar training state. This requires neither an additional network to process retrieved information nor policy retraining.

\section{Method}
\subsection{Overview}
\begin{figure*}[t]\centering
\includegraphics[width=.98\textwidth]{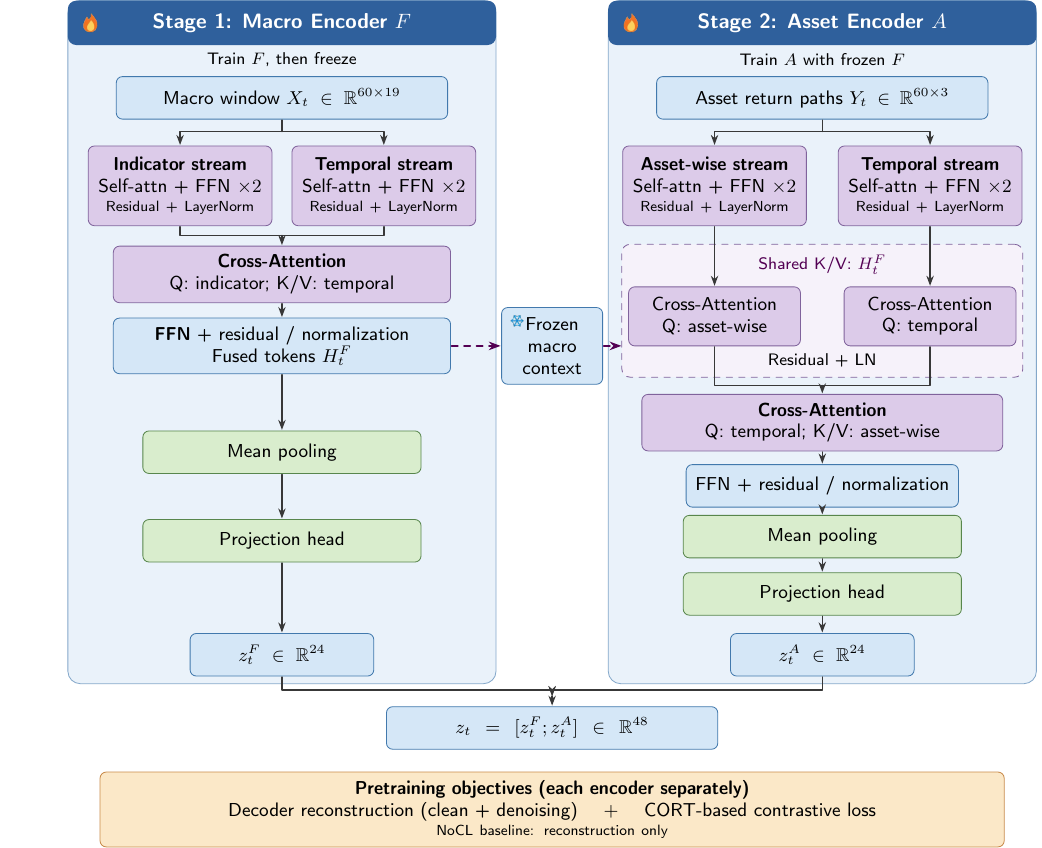}
\caption{Encoder pretraining. We first train F, then freeze its parameters and use its post-FFN fused tokens as context for both Asset cross-attention blocks. Each encoder is trained separately with reconstruction and, for CL, contrastive losses (Sections 3.2--3.4).}\label{fig:1}
\end{figure*}

Our framework comprises representation learning, policy learning, and semantic state retrieval and substitution (Figures~\ref{fig:1}--\ref{fig:3}). We train the macroeconomic encoder (F Encoder) first and freeze it before training the asset encoder (Asset Encoder). Both encoders use reconstruction and contrastive learning objectives. We then train a Soft Actor-Critic (SAC) policy with both encoders frozen. At inference time, we also freeze the policy and replace its input only when an eligible reference state exists.

Given a macroeconomic observation window $X_t$, asset return paths $Y_t$, and current portfolio weights $w_t$ at time $t$, we define the latent representations and policy input as follows:

\begin{equation}\label{eq:1}
\begin{aligned}(z_t^F,H_t^F)&=f_F(X_t),\\ z_t^A&=f_A(Y_t;H_t^F),\\ z_t&=[z_t^F;z_t^A],\quad s_t=[z_t;w_t].\end{aligned}
\end{equation}
The inputs consist of 60-day windows of 19 macroeconomic indicators and return paths for three assets. Each encoder outputs a 24-dimensional latent vector. Concatenating the resulting 48-dimensional economic representation with the three current portfolio weights yields a 51-dimensional policy input. We standardize only the latent coordinates using training-set statistics.

\subsection{Economic State Representation and Dual-Encoder Architecture}

Each encoder has two streams that model dependencies across variables and time, with self-attention and cross-attention to integrate information.

\textbf{Input and preprocessing.} We transform macroeconomic indicators into log differences, differences, or levels. We scale change variables without centering to preserve the meaning of zero, and center and scale level variables. Asset inputs are cumulative simple-return paths with 60 observations (59 return increments), starting at zero. We scale them by the root mean square (RMS) computed on the training set. Each input window contains observations up to its decision date, and evaluation uses preprocessing statistics estimated on the training set. Appendix A gives the preprocessing details.

\textbf{Macroeconomic encoder (F Encoder).} The indicator-wise stream projects the full time series of each indicator into a token, whereas the temporal stream projects the indicators at each time step into a token. We use learned indicator identity embeddings and sinusoidal positional encodings, respectively. Each stream contains two self-attention and feed-forward network (FFN) blocks with pre-normalization and residual connections. Indicator tokens then query temporal keys and values through cross-attention (Equation~\eqref{eq:2}).

\begin{equation}\label{eq:2}
\begin{aligned}B_t&=\mathrm{LN}(I_t+\mathrm{CA}(I_t,U_t)),\\H_t^F&=B_t+\mathrm{FFN}_F(\mathrm{LN}(B_t)),\\z_t^F&=p_F(\mathrm{Mean}(H_t^F)).\end{aligned}
\end{equation}
Mean pooling and a projection head map the $19\times64$ fused tokens to a 24-dimensional latent vector. We retain the fused tokens as context for the Asset Encoder.

\textbf{Asset encoder (Asset Encoder).} The asset-wise and temporal streams each contain two self-attention and FFN blocks and produce $3\times64$ and $60\times64$ tokens, respectively. Each stream queries the fused tokens from the frozen F Encoder, which serve as keys and values. A final cross-attention block integrates the two streams using the context-conditioned temporal tokens as queries and the context-conditioned asset tokens as keys and values. The cross-attention and FFN sublayers use residual connections and layer normalization (LN), as in Equation~\eqref{eq:3}.

\begin{equation}\label{eq:3}
\begin{aligned}\widehat A_t&=C_1(A_t,H_t^F),\\\widehat U_t&=C_2(V_t,H_t^F),\\Z_t^A&=C_3(\widehat U_t,\widehat A_t),\\z_t^A&=p_A(\mathrm{Mean}(Z_t^A)).\end{aligned}
\end{equation}
Mean pooling over the 60 resulting temporal tokens and a projection head produce a 24-dimensional asset representation. The projection heads for F and Asset are LN--Linear--GELU--Linear--LN and LN--Linear--LN, respectively.

\subsection{CORT-Based Dual Semantic Similarity}
We adapt CORT \cite{ref4}, which accounts for both the magnitude and direction of changes in time series, to multivariate economic observations. We compute separate similarity scores for macroeconomic and asset states.

For each channel, we compute the distance between two observation paths and the cosine similarity between their directions. For already-differenced macroeconomic indicators, the preprocessed observations serve as direction vectors. For level indicators (BAA spread, log VIX, and NFCI) and cumulative asset return paths, we use first differences. If either direction vector has a norm close to zero, we set the directional cosine similarity to zero.

We weight all time steps equally. The distance and directional similarity for channel $k$ are given by

\begin{equation}\label{eq:4}
\begin{aligned}e_k&=\sqrt{T^{-1}\|x-y\|_2^2},\\c_k&=\frac{v(x)^\top v(y)}{\|v(x)\|_2\|v(y)\|_2}.\end{aligned}
\end{equation}
Agreement in direction reduces the channel-wise distance, whereas disagreement increases it. We aggregate channel distances and map the result to a similarity score using a radial basis function (RBF):

\begin{equation}\label{eq:5}
\begin{aligned}D_q(i,j)&=\sqrt{\frac{1}{m_q}\sum_k\left(\frac{2e_k}{1+\exp(\kappa c_k)}\right)^2},\\ S_q(i,j)&=\exp[-D_q(i,j)^2/(2\sigma_q^2)],\\&\hspace{2em}q\in\{F,A\}.\end{aligned}
\end{equation}
We aggregate 19 channels for macroeconomic states and three for asset states. Similarity scores range from zero to one. We label pairs positive if their similarity is at least the upper threshold, negative if it is at most the lower threshold, and unknown otherwise. To avoid overlapping windows, we consider only pairs separated by at least 60 observation rows.

Both contrastive learning and retrieval use these scores computed from observed paths, not latent vectors.

\subsection{Contrastive Representation Learning}
\textbf{Reconstruction.} A decoder reconstructs the original input from each encoder's latent vector alone, using both clean and Gaussian-noise-corrupted inputs. We use the Smooth-L1 loss. For the Asset Encoder, we additionally penalize reconstruction errors in increments of the cumulative return paths, scaled by their training-set RMS (Equation~\eqref{eq:6}).

\begin{equation}\label{eq:6}
\begin{aligned}R_F&=H_\beta(\widehat X,X),\\R_A&=H_\beta(\widehat Y,Y)+\lambda_\Delta H_\beta(\Delta\widehat Y/\eta,\Delta Y/\eta).\end{aligned}
\end{equation}
\textbf{Contrastive learning.} Using the similarity functions in Section 3.3, we compare anchor representations with those in a training reference memory. We stop gradients through reference vectors and measure distance by RMS-normalized L2 distance before Z-score normalization:

\begin{equation}\label{eq:7}
d_{ij}^q=\|z_i^q-\mathrm{sg}(z_j^q)\|_2/\sqrt{d_q}.
\end{equation}
For positive pairs, we penalize distances above a margin; for negative pairs, we penalize distances below a margin:

\begin{equation}\label{eq:8}
\begin{aligned}L_P^q&=\mathbb E_{i\in I_q}\mathbb E_{j\in P_q(i)}[d_{ij}^q-m_q^+]_{+}^{2},\\L_N^q&=\mathbb E_{i\in I_q}\mathbb E_{j\in N_q(i)}[m_q^--d_{ij}^q]_{+}^{2}.\end{aligned}
\end{equation}
We retain anchors with both eligible positive and negative references. Unknown pairs incur no margin loss. We recompute reference vectors in evaluation mode at each epoch.

\textbf{Training objective.} The objective combines clean reconstruction, denoising reconstruction, and the positive and negative contrastive losses:

\begin{equation}\label{eq:9}
\begin{aligned}L_q&=\lambda_c L_{q,c}+\lambda_d L_{q,d}\\&\quad+\lambda_P L_P^q+\lambda_N L_N^q.\end{aligned}
\end{equation}
We follow the training order in Section 3.1. Appendix A specifies the loss weights, margins, and training settings.

\subsection{Portfolio Policy Learning}

\begin{figure*}[t]\centering
\includegraphics[width=.98\textwidth]{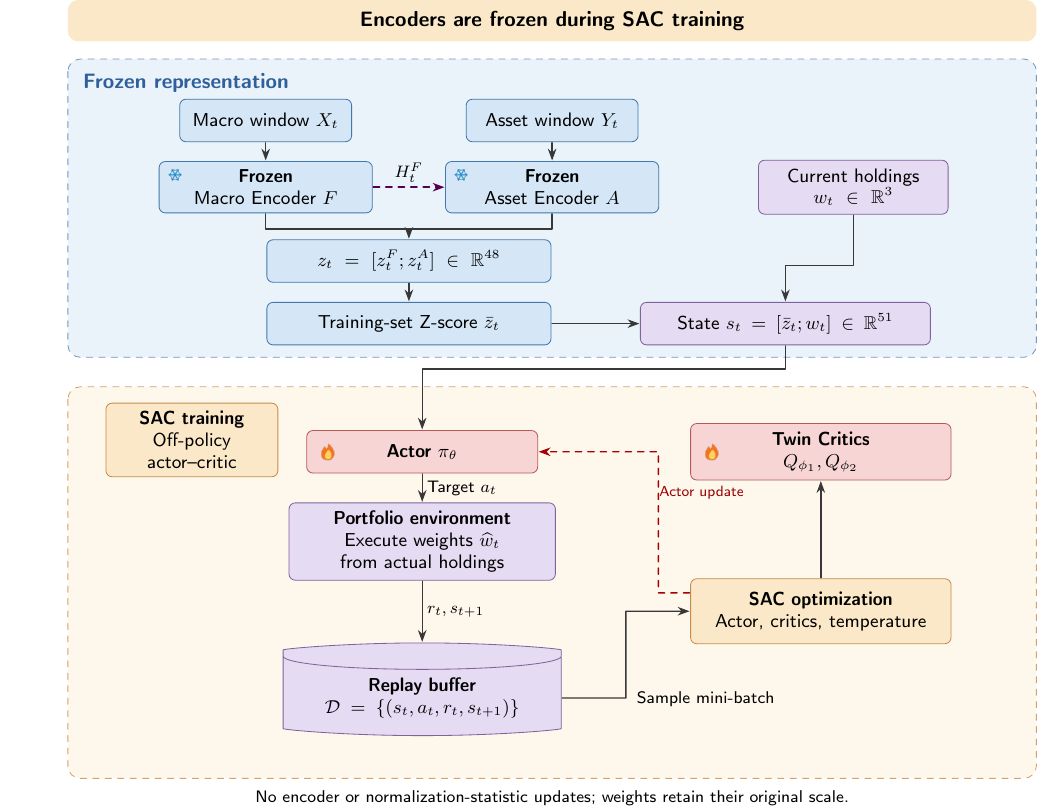}
\caption{SAC training with frozen encoders. The Asset Encoder receives the fused macroeconomic context. Only the 48-dimensional latent representation is standardized using training-set statistics; the actual portfolio weights retain their original scale. The actor outputs target weights, and the environment executes trades and stores transitions for off-policy updates.}\label{fig:2}
\end{figure*}

We use Soft Actor-Critic (SAC) \cite{ref5} for continuous portfolio allocation and train the policy on 51-dimensional inputs consisting of economic representations from the frozen encoders and current portfolio weights (Figure~\ref{fig:2}).

\textbf{Environment and action space.} We model portfolio allocation as an approximate Markov decision process (MDP), assuming that market prices are exogenous to the policy's actions.

The actor outputs the parameters of a Gaussian distribution over two logits. We use tanh and softmax transformations to obtain target weights for three assets and enforce lower and upper allocation bounds. The target weights sum to one.

We execute trades from the actual current portfolio, accounting for transaction costs and a turnover cap. If current weights violate the allocation bounds, restoring feasibility takes precedence over the turnover constraint.

\textbf{Reward function.} We reward realized returns net of transaction costs and penalize ex ante volatility estimated from historical return covariance, one-way turnover, and excessive exposure to short-term Treasuries (SHY). We compute the reward from post-trade weights and the subsequent net return:

\begin{equation}\label{eq:10}
\begin{aligned}\mathcal R_t&=R_{t+1}^{\rm net}/s_r-\lambda_\sigma\sigma_t(\widehat w_t)/s_\sigma\\&\quad-\lambda_\tau\tau_t/s_\tau\\&\quad-\lambda_b([\widehat w_{t,\mathrm{SHY}}-b_{\mathrm{SHY}}]_+/s_b)^2.\end{aligned}
\end{equation}
We scale each reward term before combining them. SAC trains the actor and two critics off-policy using the replay buffer. Evaluation uses deterministic mean actions from the frozen actor. Appendix A specifies reward weights, trading constraints, and training settings.

\subsection{Dual Semantic Similarity-Based State Retrieval and Substitution}

\begin{figure*}[t]\centering
\includegraphics[width=.98\textwidth]{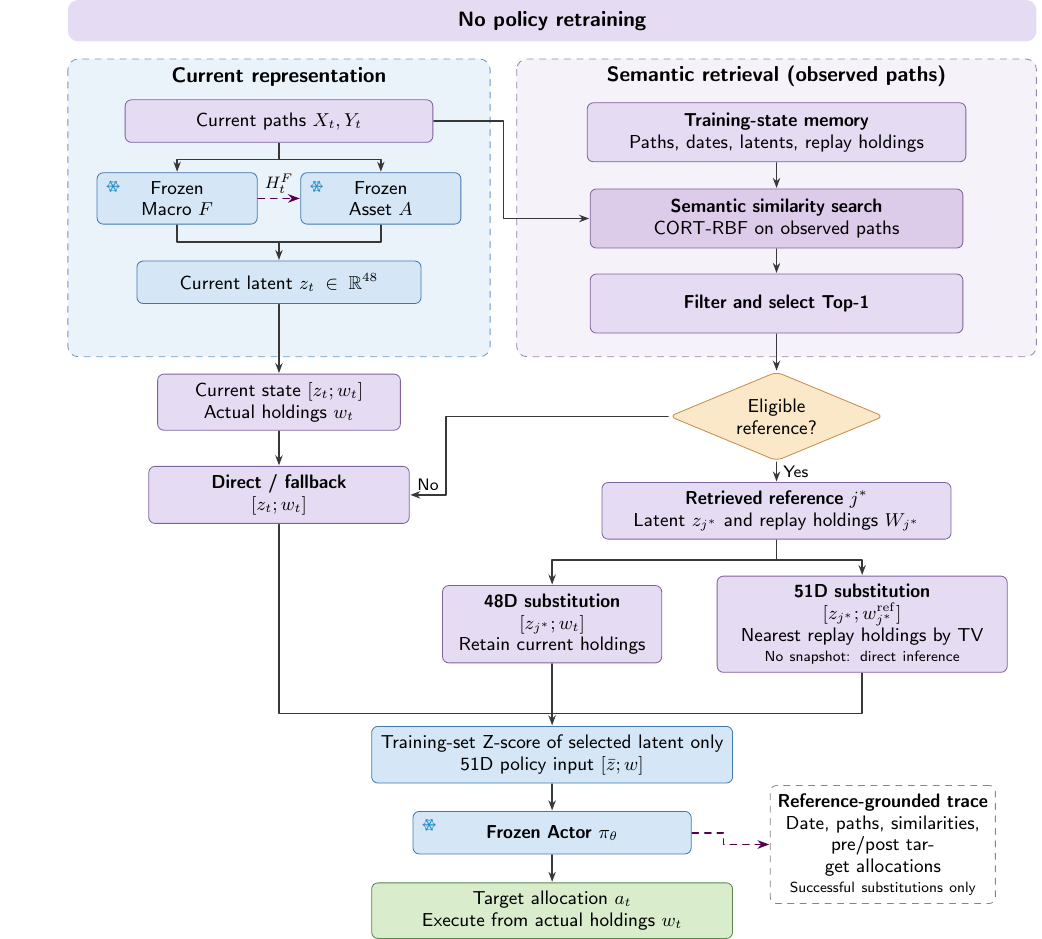}
\caption{Retrieval-based inference with frozen parameters. Candidate selection and ranking use CORT-RBF similarities of observed paths (Equation~\eqref{eq:11}), not latent distances. The selected latent replaces the current latent in both substitution modes; 51D additionally selects the nearest replay holdings by TV distance. If no eligible reference (or no replay snapshot in 51D) exists, direct inference is used. Trades always start from actual portfolio weights.}\label{fig:3}
\end{figure*}

Figure~\ref{fig:3} illustrates retrieval and substitution with a frozen policy.

\textbf{Training state memory.} We store macroeconomic and asset observation paths, pretrained latent vectors, and date-indexed portfolio weights from the SAC replay buffer. The memory remains fixed after training. Only training states that satisfy the observation-row separation requirement are eligible for retrieval.

\textbf{Dual semantic similarity-based retrieval.} Using Section 3.3, we form candidates that satisfy both the asset similarity floor and the positive threshold and exclude candidates with negative macroeconomic similarity labels. We select the eligible state with the highest asset similarity:

\begin{equation}\label{eq:11}
\begin{aligned}\mathcal E_t&=\{j\in\mathrm{Train}:u_t-u_j\ge E\},\\\mathcal C_h(t)&=\{j\in\mathcal E_t:S_A(t,j)\ge\max(h,\ell_A^+),\\&\hspace{7em}S_F(t,j)>\ell_F^-\},\\ j_h^*&=\arg\max_{j\in\mathcal C_h(t)}S_A(t,j).\end{aligned}
\end{equation}
We evaluate two exploratory asset similarity floors, 0.80 and 0.85 and exclude states with macroeconomic similarity at or below 0.55. Ties in asset similarity are resolved by higher macroeconomic similarity and then by the smaller training index.

Candidate selection and ranking use only CORT-RBF similarity of observed paths, not latent distance or future returns. Contrastive learning shapes the distances between current and retrieved states rather than the retrieval rule itself.

\textbf{Semantic state substitution.} In 48D substitution, we replace only the economic latent vectors and retain current portfolio weights. In 51D substitution, we also replace the weights with the SAC replay snapshot for the reference date that minimizes total variation (TV) distance from the current weights.

The policy input for the two substitution modes and the no-reference case is

\begin{equation}\label{eq:12}
\widetilde s_t=\begin{cases}[z_{j_h^*};w_t],&48\mathrm D,\\{}[z_{j_h^*};w_{j_h^*}^{\rm ref}],&51\mathrm D,\\s_t,&\text{no eligible reference}.\end{cases}
\end{equation}
In the absence of an eligible reference or a required replay snapshot, we use the current state. The encoders, actor, and training-set normalization remain fixed throughout inference. We execute trades from actual portfolio weights and evaluate realized returns.

\textbf{Representation geometry for substitution.} Finite training experience can leave high-dimensional state spaces sparsely sampled \cite{ref18}. Semantically similar states that are far apart in the representation space can induce large changes in policy inputs and consequently in actions when one state replaces the other. Clean and denoising reconstruction preserve observation information and encourage robustness to input corruption \cite{ref19}. Contrastive learning brings semantically similar states closer together. We align the representation geometry with the retrieval criterion to reduce input displacement and mitigate large changes in policy outputs during state substitution. Section 5.3 evaluates this design by comparing policy input distances and action changes for identical references and fixed portfolio weights.

\textbf{Reference-grounded explainability.} On substitution days, we record the reference date, macroeconomic and asset observation paths, similarity scores, and target allocations before and after substitution. These records identify the state actually used for inference and the basis for its selection. 

\section{Experimental Setup}

\subsection{Dataset and Temporal Split}
We use 19 macroeconomic and market indicators and closing prices for US equities (SPY), short-term Treasuries (SHY), and gold (GLD). We conduct two experiments with different training periods.

\textbf{Main experiment.} The training period runs from July 5, 2007, to December 30, 2019, with 3,152 observations. For self-supervised encoder validation, we use an internal subset of 251 observations from 2019 within the SAC training period. The out-of-sample evaluation spans January 2, 2020, to September 25, 2026, with 1,699 observations.

\textbf{Supplementary experiment.} To assess whether the results hold with a longer training period, we extend training from July 5, 2007, through December 29, 2022 (3,909 observations). We use a disjoint validation period in 2023--2024 (502 observations) and evaluate out of sample from January 2, 2025, to September 25, 2026 (439 observations).

Both evaluation periods are defined by decision dates; the final return is realized on September 28, 2026.

We align observations by the dates recorded in the source CSV and forward-fill designated variables using preceding observations. Preprocessing and latent Z-score statistics are estimated from training data alone, retrieval is restricted to training observations, and transitions crossing split boundaries are excluded from training. Historical observation windows may include observations from preceding splits. These procedures prevent the use of future-dated observations in preprocessing and inference relative to the recorded dates. Original release timestamps and historical data vintages were not verified.

The supplementary evaluation window overlaps the main evaluation window.

\subsection{Baselines and Experimental Settings}
We compare five configurations to evaluate state representation, contrastive learning, retrieval, and their combined effects.

\begin{itemize}
\item A. Raw SAC (B1): SAC without encoders, using flattened macroeconomic observations and asset return paths together with current portfolio weights.
\item B. NoCL Encoder + SAC: SAC using latent vectors from reconstruction-only dual encoders and current weights, without contrastive learning or retrieval.
\item C. CL Encoder + SAC: SAC using latent vectors from dual encoders trained with reconstruction and contrastive losses, together with current weights. No retrieval is applied.
\item D. NoCL Encoder + SAC + Retrieval: the frozen policy from B with semantic state retrieval and substitution at inference time.
\item E. CL Encoder + SAC + Retrieval (Ours): the frozen policy from C with semantic state retrieval and substitution at inference time.
\end{itemize}
Comparing A with B or C evaluates encoder-based state representation; B versus C evaluates contrastive learning. B versus D and C versus E evaluate retrieval. We examine the combined effect through D versus E and an interaction test.

\textbf{Retrieval and substitution settings.} D and E use the same retrieval rule from Section 3.6, denoted B3 (Equation~\eqref{eq:11}). Combining the asset similarity floor and the substitution scope gives four settings:

\begin{itemize}
\item S80-48: asset similarity floor 0.80, 48-dimensional substitution.
\item S80-51: asset similarity floor 0.80, 51-dimensional substitution.
\item S85-48: asset similarity floor 0.85, 48-dimensional substitution.
\item S85-51: asset similarity floor 0.85, 51-dimensional substitution.
\end{itemize}
D and E use the frozen actors from B and C, respectively, with matching seeds.

Both encoders use mean pooling. We select the encoder checkpoint with the lowest validation loss. Appendix A lists the hyperparameters and training settings.

\subsection{Evaluation Metrics and Statistical Analysis}
\textbf{Investment performance.} We evaluate seven metrics using returns net of transaction costs:

\begin{itemize}
\item Cumulative return: total return over the evaluation period.
\item Compound annual growth rate (CAGR): annualized compounded return.
\item Sharpe ratio: return adjusted for total volatility.
\item Sortino ratio: return adjusted for downside deviation.
\item Maximum drawdown (MDD): largest peak-to-trough decline in portfolio value.
\item Mean drawdown: average decline from the running peak.
\item Annualized turnover: annualized trading turnover.
\end{itemize}
We annualize using 252 trading days and set the risk-free rate and minimum acceptable return to zero for the Sharpe and Sortino ratios, respectively \cite{ref7,ref8}. Appendix A provides the metric definitions.

\textbf{Evaluation across policy seeds.} Both experiments use the same 12 distinct random seeds for SAC (1, 2, 7, 8, 11, 21, 34, 41, 42, 53, 55, 94).

We fix the encoder seed at 42 to isolate the effects of policy training seeds under a shared representation learning setting. Retrieval is evaluated against the encoder-based policy with the corresponding seed, including days without substitution because no eligible reference exists.
We weight the four retrieval settings equally and report two dispersion statistics: the cross-seed sample standard deviation of within-seed setting means and the mean of setting-specific cross-seed sample standard deviations. Both summarize individual policy performance rather than an ensemble.

\textbf{Statistical tests.} In the main experiment, we use paired comparisons across matching policy seeds. For retrieval models, we average performance over the four retrieval settings within each seed. We test cumulative return, Sharpe, Sortino, MDD, and mean drawdown, defining a decrease in either drawdown measure as an improvement.

We use a two-sided exact sign-flip test. Under the null assumption of sign exchangeability of paired differences, we enumerate all $2^{12}$ sign assignments to compute the $p$-value.

We apply the Benjamini--Hochberg (BH) procedure \cite{ref9} to the five metrics within each comparison and additionally across all 45 tests in Table~\ref{tab:2} (nine comparisons and five metrics each). We consider adjusted $q$-values below 0.05 statistically significant. BH control of the false discovery rate (FDR) assumes independence or appropriate positive dependence among tests.

\textbf{Interaction between contrastive learning and retrieval.} For each seed, we define the interaction as the difference between the retrieval effect with contrastive learning (E $-$ C) and that without contrastive learning (D $-$ B), namely (E $-$ C) $-$ (D $-$ B).

Appendix D reports effect sizes, confidence intervals, paired Wilcoxon tests, and Sharpe-ratio tests for individual retrieval settings. The supplementary experiment focuses on mean performance and cross-seed dispersion under the extended training period.

\subsection{Behavioral Analysis of State Substitution}

\textbf{Policy input distance.} For references selected using the same semantic similarity functions, we compare the L2 distances between current and reference latent vectors from reconstruction-only and contrastively trained encoders. We also compare distances in the actual policy input space after applying training-set Z-score normalization to the 48-dimensional latent vectors.

\textbf{Substitution path.} To examine action changes, we construct a linear interpolation between the normalized 48-dimensional current and reference vectors. We fix all three portfolio weights at $1/3$ to isolate changes in the economic representation.

\[\begin{aligned}w^\circ&=(1/3,1/3,1/3),\\z(\alpha)&=(1-\alpha)\bar z_t+\alpha\bar z_j,\\a(\alpha)&=\pi_\theta(z(\alpha),w^\circ),\\\alpha&=k/100,\quad k=0,\ldots,100.\end{aligned}\]
We sample 101 interpolation points from zero to one at intervals of 0.01 and compute the target allocation using the frozen actor's deterministic mean action at each point.

This interpolation is solely a diagnostic of policy outputs between the two inputs; it is not part of inference-time substitution or trade execution.

\textbf{Behavioral metrics.} We measure changes in target allocations using L2 distance and total variation (TV) distance. TV is half the sum of absolute differences between two allocations:

\[\mathrm{TV}(a,b)=\tfrac12\|a-b\|_1.\]
We use the following metrics to characterize action changes under substitution:

\begin{itemize}
\item Endpoint TV: TV between the target allocations for the current and reference states.
\item Path length: sum of L2 distances between consecutive allocations along the interpolation path.
\item Excess path length: path length minus the L2 distance between endpoint allocations.
\item Maximum segment TV: largest TV between consecutive allocations along the path.
\item TV overshoot: maximum TV from the initial allocation along the path minus endpoint TV.
\end{itemize}
\textbf{Behavioral comparison.} We analyze days on which state substitution occurs. To evaluate the effect of contrastive learning, we compare the outputs of trained actors using the same reference states and portfolio weights. We average the results over the four B3 retrieval settings within each seed and then across the 12 policy seeds. To characterize large action changes, we also average the seed- and setting-specific 90th percentiles (P90).

\subsection{Reference-Grounded Explainability and Inference Consistency}
Unless otherwise specified, the following analyses use S85-48 in the main experiment and all 12 policy seeds.

\textbf{Retrieval coverage and contribution to performance.} We compare substitution rates and mean reference similarities at each asset similarity floor. We also partition daily excess log returns relative to CL Encoder + SAC with matching seeds into substitution and non-substitution days and sum each component.

\textbf{Substitution effects by reference-action mismatch.} Under S80-51, we define the TV between the current target allocation and the reference-date replay holdings as a behavioral proxy for potential extrapolation. We group substitution-day and seed pairs into mismatch quintiles and compute counterfactual 20-trading-day gains using the difference between target allocations before and after substitution and subsequent asset returns.

\textbf{Reference similarity and temporal continuity.} We examine reference-date distributions and compare the fraction of consecutive evaluation days with references within five training trading days against shuffled reference order. We rank training states by observed-path distance and report the selected reference percentile. We also compare subsequent 20-trading-day asset return paths retrospectively.

\textbf{Reference-grounded explainability.} For the onset of the 2020 crisis, the early 2022 monetary tightening period, and the 2025 tariff shock, we compare reference dates, macroeconomic and asset return paths, semantic similarities, and target allocations before and after substitution. These analyses examine the basis for reference selection and its potential use in interpreting market regimes and reviewing investment strategies.

\textbf{Cross-seed decision consistency.} To examine whether sharing reference states reduces differences across policy seeds, we fix the three portfolio weights at $1/3$ and compare target allocations from 12 policies given the current or reference state. We measure the number of seeds agreeing on the highest-weight asset, the fraction of days with agreement among at least 10 seeds, and the mean cross-seed TV between target allocations.

\section{Results}

\subsection{Main Experiment (2020--2026): Out-of-Sample Inference Performance}
As shown in Table~\ref{tab:1}, our method (E) improved the mean of all seven metrics over CL Encoder + SAC (C) in each retrieval setting. Averaged over the four settings, retrieval improved profitability (cumulative return from 105.07\% to 143.16\%, +36.26\%; CAGR +25.35\%) and risk-adjusted performance (Sharpe from 0.903 to 1.094, +21.15\%; Sortino +21.90\%), while reducing risk (MDD from 19.91\% to 18.37\%, a relative reduction of 7.72\%; mean drawdown $-16.31$\%) and annualized turnover ($-6.67$\%).

\begin{table*}[!t]
\centering
\caption{Out-of-sample investment performance, 2020--2026. Mean and sample standard deviation.}
\label{tab:1}
\footnotesize
\setlength{\tabcolsep}{4pt}
\setlength{\arrayrulewidth}{1.1pt}
\begin{adjustbox}{max width=\linewidth}
\begin{tabular}{lrrrrrrr}
\toprule
\textbf{Model} & \textbf{Return \ensuremath{\uparrow}} & \textbf{CAGR \ensuremath{\uparrow}} & \textbf{Sharpe \ensuremath{\uparrow}} & \textbf{Sortino \ensuremath{\uparrow}} & \textbf{MDD \ensuremath{\downarrow}} & \textbf{Mean DD \ensuremath{\downarrow}} & \textbf{Turnover \ensuremath{\downarrow}} \\
\midrule
A: B1 (Raw SAC) & 89.57 \ensuremath{\pm} 18.93 & 9.89 \ensuremath{\pm} 1.63 & 0.83 \ensuremath{\pm} 0.12 & 1.19 \ensuremath{\pm} 0.19 & 19.41 \ensuremath{\pm} 1.93 & 4.60 \ensuremath{\pm} 0.80 & 11.88 \ensuremath{\pm} 0.32 \\
B: NoCL Encoder + SAC & 117.64 \ensuremath{\pm} 23.16 & 12.15 \ensuremath{\pm} 1.78 & 0.98 \ensuremath{\pm} 0.12 & 1.39 \ensuremath{\pm} 0.19 & 18.80 \ensuremath{\pm} 2.42 & 3.17 \ensuremath{\pm} 0.68 & 12.13 \ensuremath{\pm} 0.18 \\
C: CL Encoder + SAC & 105.07 \ensuremath{\pm} 19.65 & 11.18 \ensuremath{\pm} 1.57 & 0.90 \ensuremath{\pm} 0.13 & 1.28 \ensuremath{\pm} 0.21 & 19.91 \ensuremath{\pm} 2.49 & 4.17 \ensuremath{\pm} 1.03 & 11.57 \ensuremath{\pm} 0.42 \\
D: NoCL + Retrieval (4-setting mean) & 133.55 \ensuremath{\pm} 16.96 & 13.37 \ensuremath{\pm} 1.18 & 1.01 \ensuremath{\pm} 0.10 & 1.44 \ensuremath{\pm} 0.15 & 20.55 \ensuremath{\pm} 1.45 & 3.00 \ensuremath{\pm} 0.41 & 11.18 \ensuremath{\pm} 0.34 \\
\hline
\multicolumn{1}{|l}{{\bfseries\boldmath E: CL + Retrieval (ours, 4-setting mean)}} & {\bfseries\boldmath 143.16 \ensuremath{\pm} 24.05} & {\bfseries\boldmath 14.02 \ensuremath{\pm} 1.70} & {\bfseries\boldmath 1.09 \ensuremath{\pm} 0.14} & {\bfseries\boldmath 1.56 \ensuremath{\pm} 0.22} & {\bfseries\boldmath 18.37 \ensuremath{\pm} 2.91} & {\bfseries\boldmath 3.49 \ensuremath{\pm} 0.80} & \multicolumn{1}{r|}{{\bfseries\boldmath 10.80 \ensuremath{\pm} 0.45}} \\
\bottomrule
\end{tabular}
\end{adjustbox}
\par\vspace{3.36pt}{\scriptsize Return, CAGR, MDD, and mean drawdown are percentages; turnover is annualized. For D and E, SD is the sample SD across seeds of the within-seed mean over four settings.}
\end{table*}

The minimum cumulative return across seeds increased from 78.19\% for C to 97.15--104.55\% across the retrieval settings. S80-51 improved cumulative returns for all 12 seeds; S80-48 improved cumulative return, Sharpe, Sortino, and MDD simultaneously for 10 of 12 seeds.

The mean setting-specific cross-seed standard deviation of cumulative return increased by 25.28\% relative to C. The paired Pitman--Morgan variance test found no significant difference after multiple-testing correction (Appendix D).

\subsection{Component-wise Contributions and Interaction Effects}
We examine state representation, retrieval, and their combined effects through seed-matched comparisons of A--E (Table~\ref{tab:2}). Unless otherwise indicated, $q$-values denote BH-adjusted values within each comparison.

\begin{table*}[!t]
\centering
\caption{Paired comparisons for 2020--2026: unadjusted $p$-values and BH-adjusted $q$-values.}
\label{tab:2}
\footnotesize
\setlength{\tabcolsep}{4pt}
\begin{adjustbox}{max width=\linewidth}
\begin{tabular}{lrrrrr}
\toprule
\textbf{Comparison} & \textbf{Return} & \textbf{Sharpe} & \textbf{Sortino} & \textbf{MDD} & \textbf{Mean DD} \\
\midrule
B\ensuremath{-}A & \textbf{0.0020/0.0049} & \textbf{0.0034/0.0057} & \textbf{0.0073/0.0092} & 0.3794/0.3794 & \textbf{0.0005/0.0024} \\
C\ensuremath{-}A & 0.0430/0.2148 & 0.1226/0.2325 & 0.1821/0.2325 & 0.5713/0.5713 & 0.1860/0.2325 \\
C\ensuremath{-}B & 0.2485/0.2529 & 0.2158/0.2529 & 0.2529/0.2529 & 0.1978/0.2529 & 0.0068/0.0342\ensuremath{\dagger} \\
D\ensuremath{-}A & \textbf{0.0005/0.0012} & \textbf{0.0020/0.0024} & \textbf{0.0020/0.0024} & 0.1201/0.1201 & \textbf{0.0005/0.0012} \\
D\ensuremath{-}B & 0.0718/0.1794 & 0.4404/0.4536 & 0.4536/0.4536 & 0.0410/0.1794 & 0.2134/0.3556 \\
E\ensuremath{-}C & \textbf{0.0010/0.0024} & \textbf{0.0010/0.0024} & \textbf{0.0015/0.0024} & \textbf{0.0415/0.0415} & \textbf{0.0029/0.0037} \\
E\ensuremath{-}D & 0.1729/0.1729 & \textbf{0.0181/0.0409} & \textbf{0.0259/0.0409} & \textbf{0.0044/0.0220} & 0.0327/0.0409\ensuremath{\dagger} \\
(E \ensuremath{-} C) \ensuremath{-} (D \ensuremath{-} B) & 0.0571/0.0571 & \textbf{0.0176/0.0342} & \textbf{0.0205/0.0342} & \textbf{0.0093/0.0342} & \textbf{0.0376/0.0470} \\
E\ensuremath{-}A & \textbf{0.0010/0.0024} & \textbf{0.0015/0.0024} & \textbf{0.0015/0.0024} & 0.3418/0.3418 & \textbf{0.0073/0.0092} \\
\bottomrule
\end{tabular}
\end{adjustbox}
\par\vspace{2pt}{\scriptsize Each cell reports $p/q$ with BH correction over five metrics per comparison. \ensuremath{\dagger} denotes significant deterioration. Retrieval configurations use the within-seed mean over four settings.}
\end{table*}
\textbf{Dual-encoder state representation.} Relative to A, B significantly improved cumulative return (89.57\% to 117.64\%), Sharpe (0.830 to 0.979), Sortino (1.186 to 1.388), and mean drawdown (4.598\% to 3.171\%; $q<0.05$). The complete comparisons, including MDD and C versus A, are reported in Table~\ref{tab:2}.

\textbf{State retrieval and substitution.} Retrieval with contrastive learning (E $-$ C) significantly improved all five tested metrics: cumulative return (+38.10 percentage points [pp]), Sharpe (+0.191), Sortino (+0.280), MDD ($-1.537$~pp), and mean drawdown ($-0.681$~pp; $q<0.05$). Four of the five metrics improved for 11 of 12 seeds. In contrast, retrieval without contrastive learning (D $-$ B) increased return (+15.91~pp), Sharpe (+0.033), and Sortino (+0.048) but also MDD (+1.76~pp), with no significant improvement after correction.

\textbf{Interaction between contrastive learning and retrieval.} The benefits of contrastive learning emerge most clearly when combined with retrieval. Contrastive learning alone (C $-$ B) lowered mean return and risk-adjusted performance and increased mean drawdown (+1.001~pp, $q=0.0342$). The interaction (E $-$ C) $-$ (D $-$ B) improved Sharpe (+0.158), Sortino (+0.232), and MDD (additional reduction of 3.296~pp; all $q=0.0342$), as well as mean drawdown (additional reduction of 0.506~pp, $q=0.0470$). The return interaction was +22.18~pp ($q=0.0571$). MDD benefited more from retrieval with contrastive learning in 11 of 12 seeds. E outperformed D significantly in Sharpe, Sortino, and MDD, while mean drawdown increased (+0.495~pp, $q=0.0409$).

After BH correction across all 45 tests, the interactions for Sharpe ($q=0.0387$), Sortino ($q=0.0419$), and MDD ($q=0.0220$) remained significant. The common retrieval rule holds reference selection fixed across the contrastive-learning conditions and supports the joint design of representation learning and inference.

\textbf{Overall performance.} Relative to Raw SAC (A), E significantly improved cumulative return (+53.60~pp), Sharpe (+0.263), Sortino (+0.375; each $q=0.0024$), and mean drawdown ($-1.105$~pp, $q=0.0092$). Table~\ref{tab:2} reports the full comparison.

\subsection{Semantic Latent Space and Behavioral Analysis}

\subsubsection{Semantic Structure of the Latent Space}
To evaluate the geometry induced by contrastive learning, we group training-state pairs into positive, unknown, and negative classes and compare L2 distances between 24-dimensional encoder outputs. We also compute Pearson and Spearman correlations between semantic similarity and latent distance.

\begin{table*}[!t]
\centering
\caption{Mean latent L2 distances and correlations between similarity and distance in the training period.}
\label{tab:3}
\footnotesize
\setlength{\tabcolsep}{4pt}
\begin{adjustbox}{max width=\linewidth}
\begin{tabular}{lrrrrrrrr}
\toprule
\textbf{Experiment} & \textbf{Encoder} & \textbf{Pairs} & \textbf{P\ensuremath{\downarrow}} & \textbf{U} & \textbf{N\ensuremath{\uparrow}} & \textbf{N/P \ensuremath{\uparrow}} & \textbf{Pearson \ensuremath{\downarrow}} & \textbf{Spearman \ensuremath{\downarrow}} \\
\midrule
2020 & F & 31,484 & 2.905 & 4.360 & 8.323 & 2.86 & -0.887 & -0.887 \\
2020 & Asset & 31,484 & 3.109 & 5.335 & 8.330 & 2.68 & -0.958 & -0.962 \\
2025 & F & 31,785 & 2.540 & 4.108 & 8.494 & 3.34 & -0.893 & -0.886 \\
2025 & Asset & 31,785 & 3.163 & 5.303 & 8.086 & 2.56 & -0.961 & -0.966 \\
\bottomrule
\end{tabular}
\end{adjustbox}

\end{table*}
In Table~\ref{tab:3}, mean latent distances in the main experiment increase from positive to unknown to negative pairs (F: 2.905, 4.360, 8.323; Asset: 3.109, 5.335, 8.330). The same ordering holds in the supplementary experiment, with negative-to-positive mean distance ratios of 2.56--3.34 across the two experiments. Unknown pairs occupy an intermediate position on average despite having no explicit margin loss, suggesting that distances reflect levels of semantic similarity.

Semantic similarity and latent distance are strongly negatively correlated (Pearson $-0.961$ to $-0.887$; Spearman $-0.966$ to $-0.886$). Asset Spearman correlations of $-0.962$ and $-0.966$ in the two experiments show that the representation preserves the ranking of observed-path similarities. Appendix B reports the latent distance distributions for training-state pairs and validation losses.

\subsubsection{Latent Distance Between Current and Reference States}
Since retrieval uses observed paths, reference similarities and the number of substitution days are identical with and without contrastive learning (1,446 days at floor 0.80; 1,329 days at floor 0.85). At a given floor, 48D and 51D substitution use the same economic latent representations. Table~\ref{tab:4} in Appendix B therefore compares distances to the same references.

At floor 0.80, contrastive learning reduced mean latent distances for macroeconomic states (5.750 to 3.714, $-35.40$\%), asset states (3.008 to 2.501, $-16.85$\%), and combined economic states (6.574 to 4.533, $-31.05$\%). At floor 0.85, the corresponding reductions were 35.98\%, 16.55\%, and 31.65\% (combined distance from 6.479 to 4.429). The P90 of the combined distance fell by 28.77\% and 29.87\% at the two floors. These results show closer alignment between semantic similarity and latent distance even for out-of-sample states.

\subsubsection{Normalized Policy Input Distance and Behavioral Changes}
We use the diagnostic interpolation in Section 4.4 to compare input distances after Z-score normalization and the resulting action changes.

\begin{table*}[!t]
\centering
\caption{Normalized policy input distances and behavioral diagnostics (B3, 12 seeds). Normalized input distances are dimensionless; action-space distances are in percentage points of portfolio weight.}
\label{tab:5}
\footnotesize
\setlength{\tabcolsep}{4pt}
\begin{adjustbox}{max width=\linewidth}
\begin{tabular}{lrrrrrr}
\toprule
\textbf{Metric} & \textbf{Mean NoCL} & \textbf{Mean CL} & \textbf{Reduction} & \textbf{P90 NoCL} & \textbf{P90 CL} & \textbf{Reduction} \\
\midrule
Z-score 48D L2 & 7.819 & 6.632 & 15.17\% & 9.842 & 8.432 & 14.32\% \\
Endpoint TV & 37.401 & 35.103 & 6.14\% & 67.463 & 67.408 & 0.08\% \\
Path length (L2) & 88.197 & 81.146 & 8.00\% & 177.162 & 169.750 & 4.18\% \\
Excess path length (L2) & 36.899 & 32.995 & 10.58\% & 128.620 & 110.736 & 13.90\% \\
Maximum segment TV & 5.433 & 4.601 & 15.32\% & 11.771 & 10.406 & 11.59\% \\
TV overshoot & 6.016 & 5.201 & 13.55\% & 24.830 & 18.720 & 24.61\% \\
\bottomrule
\end{tabular}
\end{adjustbox}

\end{table*}
In Table~\ref{tab:5}, contrastive learning reduced normalized 48-dimensional input distance (mean from 7.819 to 6.632, $-15.17$\%; P90 from 9.842 to 8.432, $-14.32$\%) and endpoint action TV (from 37.401~pp to 35.103~pp, $-6.14$\%). Mean TV from the initial action was also lower at each interpolation coefficient from 0.1 to 1.0 in steps of 0.1. Path length ($-8.00$\%), excess path length ($-10.58$\%), maximum segment TV ($-15.32$\%), and TV overshoot (mean $-13.55$\%, P90 $-24.61$\%) all decreased, supporting the design of representations for state substitution.

The reduction in mean action-change metrics demonstrates improved behavioral stability during substitution in this evaluation. Endpoint TV P90 decreased by 0.08\% (Table~\ref{tab:5}).

\subsection{Supplementary Experiment (2025--2026): Out-of-Sample Performance and Cross-Seed Consistency}
With training extended through 2022, we compare mean performance and cross-seed dispersion using the same 12 seeds and four retrieval settings.

All four retrieval settings improved the mean of all seven metrics relative to C (Table~\ref{tab:6} in Appendix C). Averaging across settings, retrieval improved profitability (cumulative return from 38.93\% to 43.62\%, +12.06\%) and risk-adjusted performance (Sharpe from 1.613 to 1.755, +8.76\%; Sortino from 2.393 to 2.642, +10.41\%), while reducing risk (MDD from 9.92\% to 8.87\%, $-10.54$\%; mean drawdown from 2.45\% to 2.09\%, $-14.92$\%). The minimum return across seeds increased from 17.01\% to 35.41--37.35\% across settings, and nine of 12 seeds improved in each setting.

\textbf{Cross-seed performance consistency.} Table~\ref{tab:7} reports changes in dispersion across policy seeds in addition to mean performance.

\begin{table*}[!t]
\centering
\caption{Relative changes in means and mean setting-specific sample standard deviations across four retrieval settings, relative to CL Encoder + SAC.}
\label{tab:7}
\footnotesize
\setlength{\tabcolsep}{4pt}
\begin{adjustbox}{max width=\linewidth}
\begin{tabular}{lrrrr}
\toprule
\textbf{Metric} & \textbf{2020–26 \ensuremath{\Delta} Mean} & \textbf{2020–26 \ensuremath{\Delta} SD} & \textbf{2025–26 \ensuremath{\Delta} Mean} & \textbf{2025–26 \ensuremath{\Delta} SD} \\
\midrule
Return \ensuremath{\uparrow} & +36.26\% & +25.28\% & +12.06\% & -45.27\% \\
CAGR \ensuremath{\uparrow} & +25.35\% & +10.88\% & +11.52\% & -46.60\% \\
Sharpe \ensuremath{\uparrow} & +21.15\% & +8.28\% & +8.76\% & -51.39\% \\
Sortino \ensuremath{\uparrow} & +21.90\% & +7.92\% & +10.41\% & -49.28\% \\
MDD \ensuremath{\downarrow} & -7.72\% & +19.36\% & -10.54\% & -50.15\% \\
Mean DD \ensuremath{\downarrow} & -16.31\% & -20.86\% & -14.92\% & -44.08\% \\
Turnover \ensuremath{\downarrow} & -6.67\% & +8.46\% & -8.56\% & -9.06\% \\
\bottomrule
\end{tabular}
\end{adjustbox}

\end{table*}
Averaged across settings, cross-seed sample standard deviations decreased for profitability (cumulative return 45.27\%, CAGR 46.60\%), risk-adjusted performance (Sharpe 51.39\%, Sortino 49.28\%), risk (MDD 50.15\%, mean drawdown 44.08\%), and turnover (9.06\%). The standard deviations of cumulative return, Sharpe, Sortino, MDD, and mean drawdown also decreased in each of the four settings. Appendices C and D provide seed-level results and paired tests.

\textbf{Substitution scope.} In the main experiment, 51D yielded higher mean cumulative return and risk-adjusted performance at both floors than 48D, with higher MDD and return dispersion. In the supplementary experiment, 48D yielded higher returns, whereas 51D yielded lower MDD and turnover. At a given floor, both modes share reference dates and substitution rates; their different input weights lead to different decision trajectories.

\subsection{Retrieval Coverage and Reference-Grounded Explainability}
Unless otherwise specified, we analyze S85-48 in the main experiment using all 12 policy seeds.

\subsubsection{Retrieval Coverage and Contribution to Performance}
\textbf{Retrieval coverage.} Table~\ref{tab:8} reports substitution rates and mean semantic similarities of retrieved references by asset similarity floor; Appendix E (Table~\ref{tab:8full}) gives the full distributions.

\begin{table*}[!t]
\centering
\caption{Retrieval coverage and mean selected-reference similarities by asset similarity floor. Reference statistics are shared by 48D and 51D. Full distributions are in Table~\ref{tab:8full}.}
\label{tab:8}
\footnotesize
\setlength{\tabcolsep}{7pt}
\begin{tabular}{lrrrr}
\toprule
\textbf{Evaluation period} & \textbf{Floor} & \textbf{Substituted / total (rate)} & \textbf{Mean asset similarity} & \textbf{Mean macro similarity} \\
\midrule
2020--2026 & 80\% & 1,446/1,699 (85.11\%) & 0.92386 & 0.83435 \\
2020--2026 & 85\% & 1,329/1,699 (78.22\%) & 0.93225 & 0.84072 \\
2025--2026 & 80\% & 437/439 (99.54\%) & 0.91522 & 0.88022 \\
2025--2026 & 85\% & 402/439 (91.57\%) & 0.92258 & 0.88270 \\
\bottomrule
\end{tabular}
\end{table*}
Raising the floor from 0.80 to 0.85 increased mean reference similarity (main experiment: asset 0.924 to 0.932, macroeconomic 0.834 to 0.841; supplementary experiment: asset 0.915 to 0.923) and reduced coverage (main experiment: 85.11\% to 78.22\%; supplementary experiment: 99.54\% to 91.57\%), establishing a trade-off between similarity and coverage.

\begin{figure*}[!t]\centering
\includegraphics[width=.88\textwidth,height=.48\textheight,keepaspectratio]{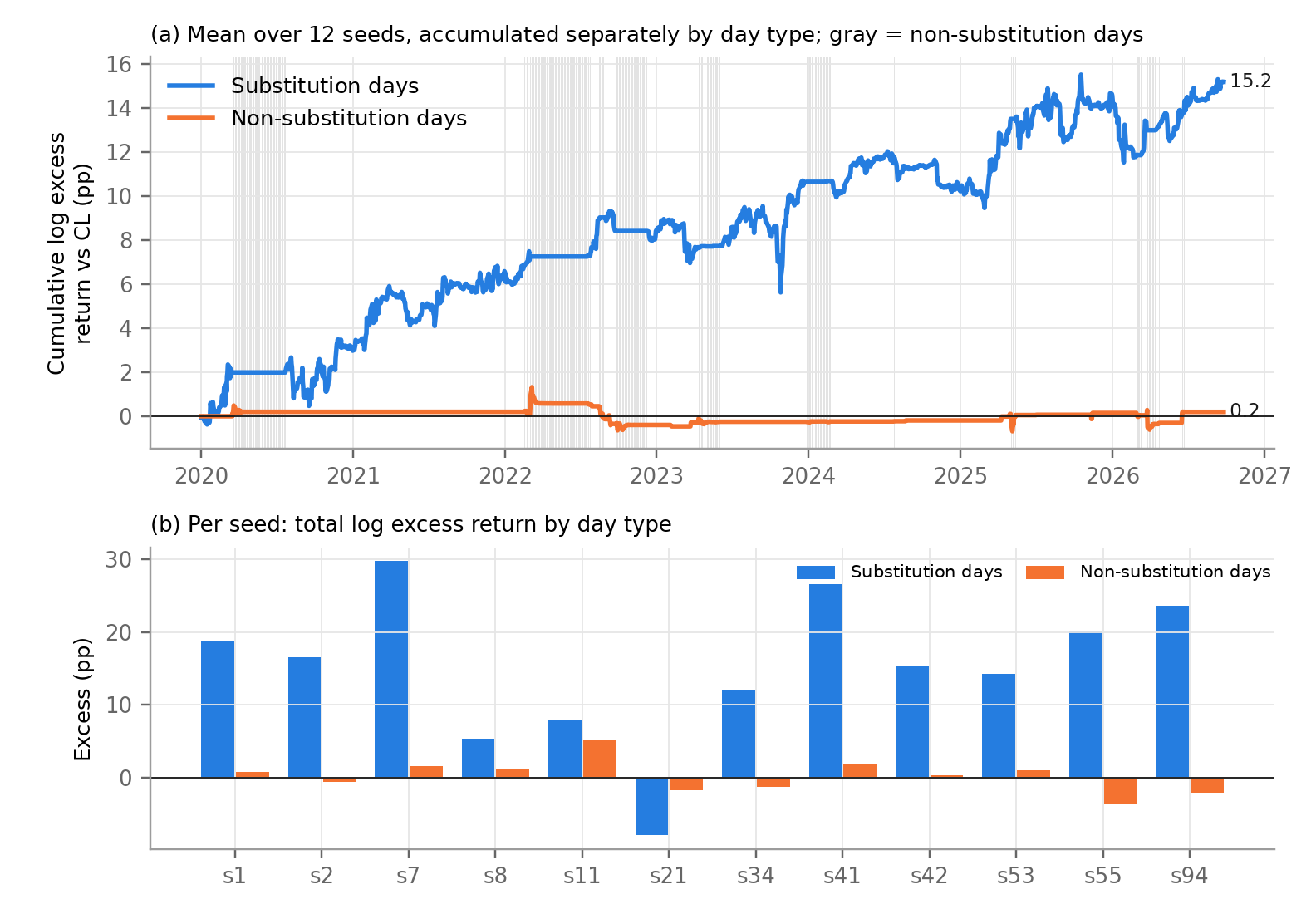}
\caption{Decomposition of daily excess log returns relative to CL Encoder + SAC into substitution and non-substitution days (main experiment, S85-48). (a) Cumulative contributions by day type, averaged over 12 seeds; gray denotes non-substitution days. (b) Totals by seed. The two contributions sum to the difference in log cumulative wealth corresponding to the cumulative returns in Table~\ref{tab:1}.}\label{fig:E1}\end{figure*}

\textbf{Contribution of substitution.} Cumulative excess log returns relative to seed-matched CL Encoder + SAC accrued primarily on substitution days (S85-48: +15.18~pp on substitution days, +0.20~pp otherwise; S80-48: +17.46~pp and $-2.00$~pp, respectively). Eleven seeds in S85-48 and all 12 in both 51D settings had positive excess log returns on substitution days. In the supplementary experiment, these returns were positive across all four settings (1.97--4.04~pp). Figure~\ref{fig:E1} partitions the realized strategy paths by day type, including the effects of prior trades on holdings.

\textbf{Substitution effects by reference-action mismatch.} To further examine whether reusing training states can compensate for limitations of direct inference, we analyze potential gains under S80-51 using the TV between the target allocation for the current state and replay weights for the reference training date.

As detailed in Table~\ref{tab:E1} and Figure~\ref{fig:E2} in Appendix E, potential 20-trading-day gains (in basis points, bp) generally increased across mismatch quintiles (Q1--Q5: $-0.1$, $-4.7$, 11.5, 24.6, 37.3~bp). The fraction of positive gains increased from 49.4\% in Q1 to 56.0\% in Q5, and the rank correlation between mismatch and potential gain was positive for 11 of 12 seeds (mean 0.069; cross-seed $t$-test, $p=0.0006$). Correlation with 60-day SPY volatility was 0.005, indicating little linear association.

The counterfactual gains suggest that reference reuse can complement direct inference when reference-action mismatch is large. The corresponding analysis of realized trading returns showed a similar direction without statistical significance.

\subsubsection{Semantic Similarity and Temporal Continuity of References}

\begin{figure*}[!t]\centering
\includegraphics[width=.90\textwidth,height=.48\textheight,keepaspectratio]{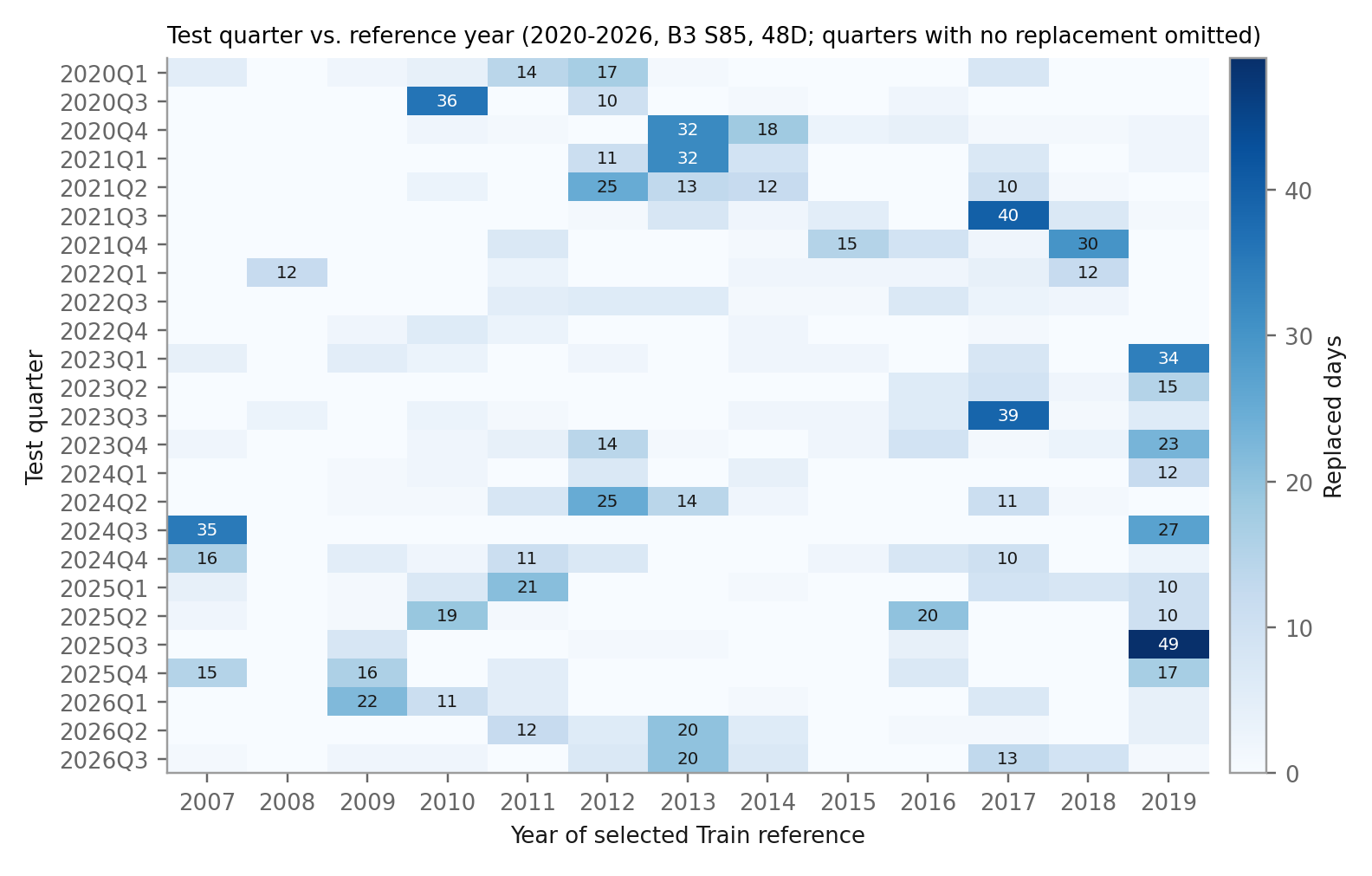}
\caption{Distribution of reference years by evaluation quarter (main experiment, S85-48). Cell values are counts of substitution days; only counts of at least 10 are annotated. The second quarters of 2020 and 2022, which had no substitution days, are omitted.}\label{fig:E3}\end{figure*}

\textbf{Reference distribution and temporal continuity.} The 1,329 substitution days used 814 distinct reference dates, with the 10 most frequent dates accounting for only 5.3\% of selections. On consecutive evaluation days, 57.1\% of references lay within five trading days of each other in the training period, compared with 1.0\% after shuffling reference order. For example, 12 of the 15 selections of states from 2008 occurred in the first quarter of 2022. These patterns indicate successive references to neighboring historical states as current market conditions evolve (Figure~\ref{fig:E3}).

\textbf{Similarity of observed paths.} The median reference percentile was 0.35\% for observed asset paths (97.6\% of references in the closest 10\%) and 23.1\% for macroeconomic paths. The corresponding supplementary results were 0.22\% and 27.5\%. The median percentile for subsequent 20-trading-day asset return paths was 40.3\% (random benchmark: 50\%). The observed-path rankings and temporal continuity support the use of retrieved states to interpret current market conditions.

\subsubsection{Reference-Grounded Explainability and Market Regime Analysis}

\textbf{An individual decision.} On January 2, 2025, the first decision date of the supplementary experiment, S85-48 selected September 23, 2021, as its reference, with asset and macroeconomic similarities of 0.96950 and 0.90847, respectively.

\begin{figure*}[!t]\centering
\includegraphics[width=.97\textwidth]{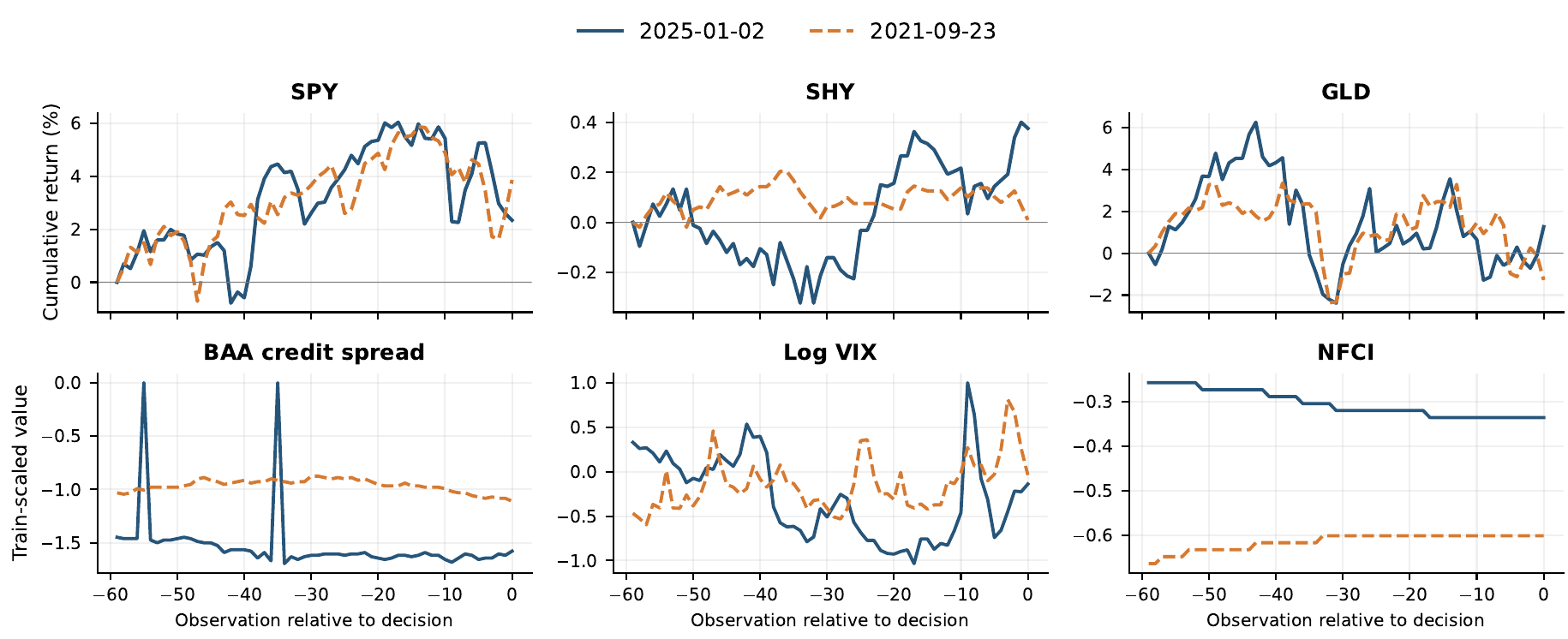}\par\vspace{3pt}
{\small\textbf{Reference selection:} $S_A=0.96950$; $S_F=0.90847$ (S85-48, supplementary experiment).}\par\vspace{4pt}
\includegraphics{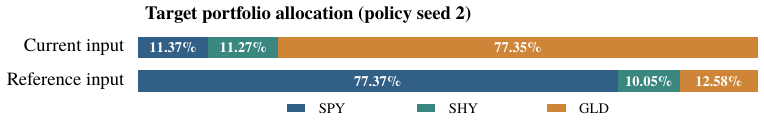}
\caption{Reference-grounded explanation of an individual decision. The current state (2025-01-02) and selected reference (2021-09-23) are compared through cumulative simple returns before normalization and three level-form macroeconomic indicators scaled using training-set statistics. The bottom panel shows target allocations from policy seed 2 before and after substitution; values are percentages rounded as reported in the source results. The figure traces the selected policy input and associated action change.}\label{fig:4}
\end{figure*}

Figure~\ref{fig:4} connects the reference selection criteria to the observed asset return paths, three representative macroeconomic indicators (BAA credit spread, log VIX, and NFCI), and the resulting target allocations.

SPY and SHY had positive cumulative returns in both windows, whereas GLD differed (1.26\% in the current window versus $-1.28$\% in the reference). For policy seed 2, target weights (SPY, SHY, GLD) changed from (11.37, 11.27, 77.35)\% under direct inference to (77.37, 10.05, 12.58)\% after substitution. On the first decision date of the main experiment (2020-01-02), the selected reference was 2013-02-11 (asset similarity 0.97176, macroeconomic similarity 0.93084). These records identify the actual source of the policy input, the selection criteria, and the associated change in action.

\textbf{References during market disruptions.} To examine whether retrieval provides coherent references as market conditions change, we study the onset of the 2020 crisis, early monetary tightening in 2022, and the 2025 tariff shock. Table~\ref{tab:10} summarizes the predominant references, semantic similarities, and changes in action agreement and cross-seed TV for each period. Appendix E (Figure~\ref{fig:E5}) provides representative observed and subsequent paths.

\begin{table*}[!t]
\centering
\caption{Reference selection and cross-seed action consistency during market disruptions (main experiment, S85-48). Similarities and agreement statistics are calculated on substitution days; arrows denote current to reference input, with portfolio weights fixed at $1/3$.}
\label{tab:10}
\footnotesize
\setlength{\tabcolsep}{3.5pt}
\begin{adjustbox}{max width=\linewidth}
\begin{tabular}{lllrrr}
\toprule
\textbf{Regime / evaluation window} & \shortstack[l]{\textbf{Substituted}\\\textbf{/ total}} & \shortstack[l]{\textbf{Predominant}\\\textbf{references (days)}} & \shortstack{\textbf{Mean}\\$S_A/S_F$} & \shortstack{\textbf{Agreement}\\$\geq$10 seeds (\%)} & \shortstack{\textbf{Cross-seed}\\\textbf{TV (pp)}} \\
\midrule
\shortstack[l]{2020 crisis onset\\2020-02-18--03-24} & 20/26 & \shortstack[l]{2011-06 (12)\\2007-11--12 (5)} & 0.931 / 0.861 & $5\to45$ & $34.6\to23.8$ \\
\addlinespace[3pt]
\shortstack[l]{2022 early tightening\\2022-01-24--03-10} & 23/33 & \shortstack[l]{2008-06 (12)\\2018-04 (6)} & 0.894 / 0.816 & $39\to70$ & $30.6\to17.2$ \\
\addlinespace[3pt]
\shortstack[l]{2025 tariff shock\\2025-03-24--04-25} & 23/24 & 2010-06 (17) & 0.889 / 0.842 & $0\to43$ & $34.3\to25.6$ \\
\bottomrule
\end{tabular}
\end{adjustbox}
\end{table*}
At the onset of the 2020 crisis, substitution occurred on 20 of 26 days, primarily referencing June 2011 and November--December 2007. As the crisis intensified, macroeconomic similarity and the number of candidates declined, with no further substitution after March 17 within this window. During early monetary tightening in 2022, substitution occurred on 23 of 33 days, mainly referencing June 2008 and April 2018. June 2008 featured rising oil prices and inflation concerns; both current and reference windows had negative cumulative equity and short-term Treasury returns and similar inflation expectations. During the 2025 tariff shock, substitution occurred on 23 of 24 days, including 17 references to June 2010. On April 10, equities declined and gold rose in both the current and reference windows. These cases illustrate how successive regime references can inform a review of investment strategies.

\subsubsection{Cross-Seed Decision Consistency}
For the 1,329 S85-48 substitution days in the main experiment, we fix each portfolio weight at $1/3$ and compare target allocations across 12 policy seeds using current and reference states.

\begin{table*}[!t]
\centering
\caption{Cross-seed consistency with reference inputs (main experiment, S85-48, 1,329 substitution days).}
\label{tab:11}
\footnotesize
\setlength{\tabcolsep}{4pt}
\begin{adjustbox}{max width=\linewidth}
\begin{tabular}{llll}
\toprule
\textbf{Metric} & \textbf{Current input} & \textbf{Reference input} & \textbf{Change} \\
\midrule
Seeds agreeing on highest-weight asset (mean) \ensuremath{\uparrow} & 7.4 & 9.6 & +2.2 \\
Days with at least 10 agreeing seeds \ensuremath{\uparrow} & 14.5\% & 57.3\% & +42.8~pp \\
Cross-seed allocation difference (mean TV) \ensuremath{\downarrow} & 35.0~pp & 20.3~pp & \ensuremath{-}14.7~pp \\
\bottomrule
\end{tabular}
\end{adjustbox}

\end{table*}
As shown in Table~\ref{tab:11}, using reference states increased agreement on the highest-weight asset (mean agreeing seeds from 7.4 to 9.6; days with at least 10 agreeing seeds from 14.5\% to 57.3\%, +42.8~pp) and reduced disagreement in the full target allocation (mean TV from 35.0~pp to 20.3~pp, a relative reduction of 42.0\%).

During market disruptions, reference inputs also tended to increase agreement on the highest-weight asset and decrease mean TV across seeds. In particular, all 12 policy seeds selected GLD as the highest-weight asset on March 12--16, 2020, when referencing states from November--December 2007.

\begin{figure*}[!t]\centering
\includegraphics[width=.98\textwidth,height=.57\textheight,keepaspectratio]{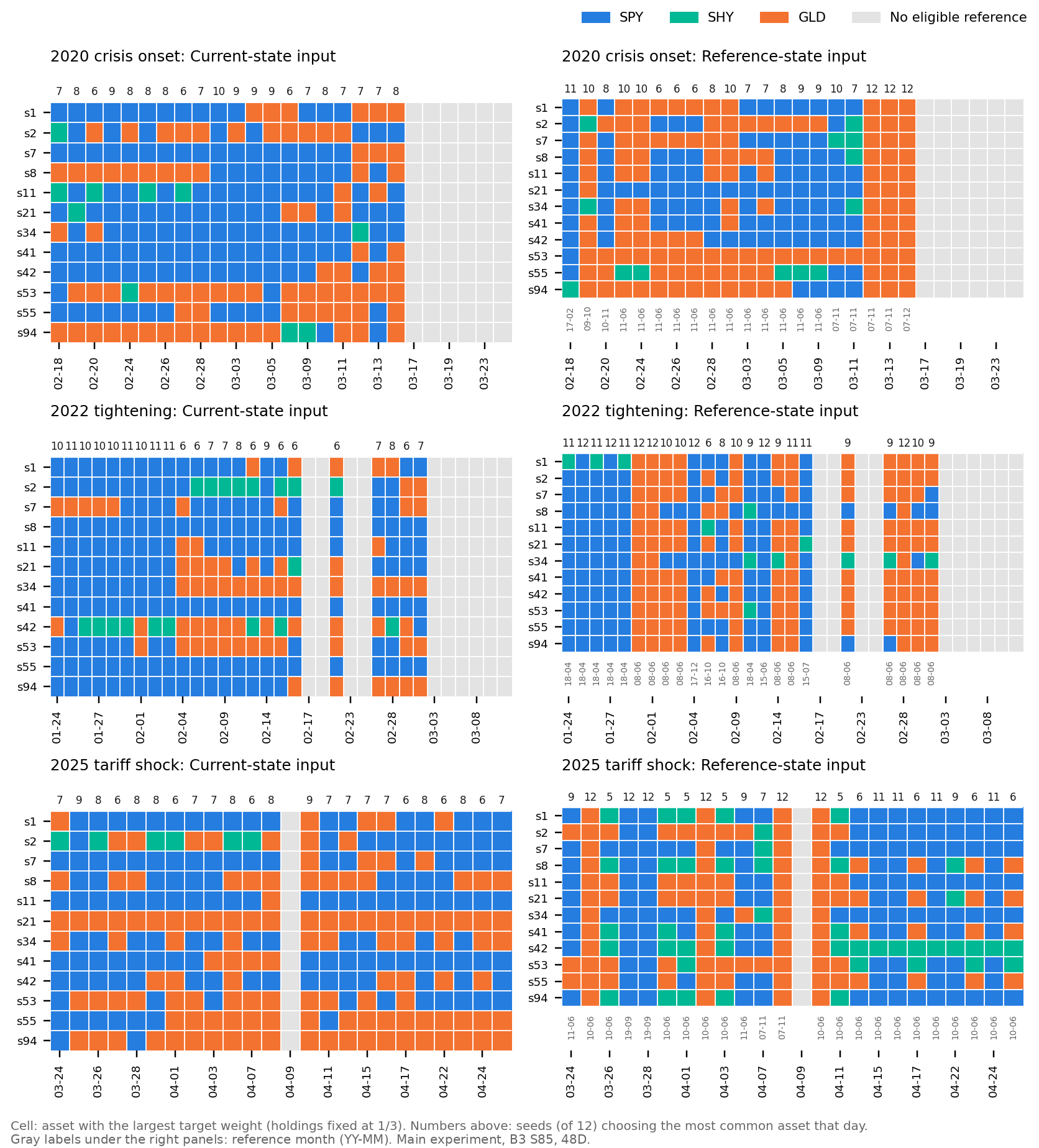}
\caption{Highest-weight asset by policy seed during market disruptions (left: current input; right: reference input; weights fixed at $1/3$). Numbers above columns count seeds selecting the most frequently selected asset. Gray labels below the right panels show reference year and month (YY-MM). Gray cells indicate days without eligible references.}\label{fig:E4}\end{figure*}

Table~\ref{tab:10} quantifies the changes by market regime; Figure~\ref{fig:E4} shows the highest-weight asset for each seed and evaluation date.

With portfolio weights fixed, these results demonstrate that reusing reference economic states improves decision consistency across independently trained policies at inference time.

\section{Discussion}
\subsection{Interpretation and Methodological Implications}
\textbf{Joint design of representation learning and inference.} The significant interaction effects on Sharpe, Sortino, and MDD demonstrate that aligning representation learning with semantic retrieval improves the effectiveness of inference-time state substitution in portfolio allocation. In our framework, the similarity criterion specifies both the geometry learned by the encoders and the references supplied to the policy.

\textbf{Behavioral stability and training experience reuse.} The reductions in normalized input distance and action changes demonstrate the benefit of aligning representation geometry with retrieval. The performance gains and reduced cross-seed action disagreement show that selective reuse of training experience can improve a frozen policy at inference time.

\textbf{Reference-grounded explainability.} The selected training state forms an explicit, inspectable component of the inference process. Its observed paths, selection criteria, and associated action changes explain the reference used for a decision; the temporal continuity of references supports interpretation of evolving market regimes.

\subsection{Scope and Limitations}
Our framework targets inference performance and decision consistency of trained policies.

\textbf{Portfolio-weight coverage.} With a single initial allocation in SAC training, subsequent weights depend on actions and market returns. The 48D mode can therefore combine a reference economic representation with a portfolio weight vector absent from training for that state. Broader weight coverage during policy learning could mitigate this issue.

\textbf{Reference availability.} When no eligible reference is available, we use direct policy inference. Alternative inference strategies for these states are left to future work.

\subsection{Future Work}
\textbf{Policy learning with relabeling.} Under exogenous market prices, we plan to augment replay with feasible alternative holdings and recomputed execution, transaction costs, rewards, and next holdings to broaden coverage of the 51-dimensional input.

\textbf{Uncertainty-aware adaptive inference.} Future work can combine training-state distributions, policy uncertainty, and input distances to select inference strategies, including uncertainty-aware decisions when no eligible reference exists.

\textbf{Policy and reward design.} We plan to investigate policy training procedures and adaptive rewards with asymmetric risk measures that distinguish upside from downside movements.

\textbf{Generalization.} Walk-forward evaluations and experiments across assets, markets, and nonfinancial reinforcement learning environments will test the broader utility of the framework.

\section{Conclusion}
We proposed a novel inference framework that jointly designs semantic similarity, latent-space geometry, and policy inference. In portfolio allocation, the framework improves out-of-sample performance without retraining the policy. The significant interaction between contrastive learning and retrieval, reductions in input distance and action changes, and improved decision consistency establish the value of coupling representation learning with state substitution. By making retrieved training states explicit inputs to the frozen policy, our framework integrates reference-grounded explainability directly into the inference process, providing traceable references for individual decisions and evolving market conditions.

Our work extends the role of representation learning beyond feature extraction for policy learning to the stable and interpretable reuse of training experience at inference time. The portfolio allocation experiments provide empirical support for this design principle, motivating its application to other reinforcement learning environments.

\FloatBarrier\clearpage\onecolumn\appendix
\renewcommand{\thetable}{\thesection\arabic{table}}
\renewcommand{\thefigure}{\thesection\arabic{figure}}
\section{Data, Implementation, and Hyperparameters}
\setcounter{table}{0}\setcounter{figure}{0}
\subsection{Hyperparameters}
\begin{table}[H]\centering\caption{Encoder and self-supervised learning settings}
\label{tab:A1}
\small\begin{tabularx}{\textwidth}{p{.43\textwidth}X}
\toprule
Encoder / self-supervised learning parameter & Value \\
\midrule
Window length and latent dimensions & 60; F 24, Asset 24 \\
Model width, heads, FFN width, dropout & 64, 4, 128, 0.1 \\
Self-attention blocks & 2 per stream in each encoder \\
Cross-attention blocks & F: 1; Asset: 3 \\
Pooling and output normalization & F mean (19 tokens), Asset mean (60 tokens), final LN24 \\
Decoder widths & F: 24–256–512–1140; Asset: 24–256–512–180 \\
F / Asset training epochs & 150 / 200 \\
Optimizer & AdamW, learning rate 0.0003 \\
Batch size & 256 \\
Denoising noise / Smooth-L1 beta & 0.05 / 1.0 \\
Clean, denoising, positive, negative loss weights & 1 each \\
Asset-path increment reconstruction & Weight 1; scaled by training-set increment RMS \\
Positive / negative latent RMS-L2 margins & 0.8 / 1.5 for both encoders \\
CORT and RBF parameters & \ensuremath{\kappa} = 2, \ensuremath{\sigma}F = 1.8, \ensuremath{\sigma}A = 1.0 \\
F Positive / Negative & SF \ensuremath{\ge} 0.88 / SF \ensuremath{\le} 0.55 \\
Asset Positive / Negative & DA \ensuremath{\le} 0.80 / DA \ensuremath{\ge} 1.70 (RBF approx. 0.726149 / 0.235746) \\
Reference memory and exclusion gap & Up to 4,096 training samples (all samples in each split); 60 rows \\
\bottomrule\end{tabularx}
\end{table}
\begin{table}[H]\centering\caption{SAC and trade execution settings}
\label{tab:A2}
\small\begin{tabularx}{\textwidth}{p{.43\textwidth}X}
\toprule
SAC / execution parameter & Value \\
\midrule
Environment interactions & 300,000 \\
Batch size & 256 \\
Discount / target update coefficient & 0.99 / 0.005 \\
Actor, critic, and temperature learning rates & 0.0003 each (Adam) \\
Automatic temperature tuning / target entropy & Enabled / -2 \\
Logit scale & 4 \\
Initial weights / asset weight bounds & (0.3, 0.6, 0.1) / 0.1–0.8 \\
One-way turnover cap / trading cost & 0.05 / 10~bp \ensuremath{\times} realized one-way turnover \\
Reward scales (sr , s\ensuremath{\sigma} , s\ensuremath{\tau} , sb ) & (0.01, 0.01, 0.1, 0.1) \\
Reward weights (\ensuremath{\lambda}\ensuremath{\sigma} , \ensuremath{\lambda}\ensuremath{\tau} , \ensuremath{\lambda}b ) & (0.05, 0.01, 0.005) \\
Ex ante risk window / SHY penalty threshold & 60 rows / 0.4 \\
\bottomrule\end{tabularx}
\end{table}
\subsection{Preprocessing and Implementation Details}
\begin{table}[H]\centering\caption{Preprocessing of macroeconomic channels}
\label{tab:A3}
\small\begin{tabularx}{\textwidth}{lXX}
\toprule
Economic category & CSV column names & Transformation \\
\midrule
Production and employment & IP\_MFG\_IDX, PAYEMS & Log difference \\
Prices & CPI\_IDX, PCEPI & Log difference \\
Money and liquidity & M2\_BIL\_USD, WALCL, TOTRESNS & Log difference \\
Rates and inflation expectations & UST10Y\_PCT, \textasciicircum{}IRX, \textasciicircum{}TYX, T10YIE, TIP & Difference \\
Credit and financial conditions & BAA\_SPREAD\_PCT, NFCI & Level \\
Market volatility & VIX\_CLOSE & Log level \\
Commodities, FX, and equities & WTI\_USD, DXY\_CLOSE, HG=F, \textasciicircum{}RUT & Log difference \\
\bottomrule\end{tabularx}
\end{table}
The dataset contains 9,380 daily observations from 1990-01-01 through 2026-09-28. We forward-fill designated monthly and weekly variables after transformation. We treat all zero-valued monthly changes as missing. We replace remaining missing macroeconomic values with zero after transformation. Change variables are scaled by their training-set standard deviations without centering; level variables are centered and scaled using training-set means and standard deviations. For asset $a$, we define
\[
C_{t,k,a}=\prod_{l=1}^{k}(1+r_{t-T+1+l,a})-1,\qquad C_{t,0,a}=0,\qquad Y_{t,k,a}=C_{t,k,a}/\rho_a.
\]
where $\rho_a$ is the training-set path RMS with a floor of $10^{-5}$. The increment RMS for Asset reconstruction has a floor of $10^{-6}$. During Asset training, we do not add noise to the frozen macroeconomic tokens used as conditioning information. The Smooth-L1 loss is $e^2/(2\beta)$ for $|e|<\beta$ and $|e|-\beta/2$ otherwise. The shared self-attention block is
\[
B=X+\mathrm{Drop}(\mathrm{MHA}(\mathrm{LN}(X),\mathrm{LN}(X),\mathrm{LN}(X))),\qquad B+\mathrm{Drop}(\mathrm{FFN}(\mathrm{LN}(B))).
\]
The Asset cross-attention blocks apply LN after the residual connection in each sublayer. Section 3 defines the final Asset cross-attention and F cross-attention. The model width is 64. For SAC, we impose a floor of $10^{-3}$ on the training-set standard deviation of each latent coordinate, without clipping values. The actor backbone consists of two 128-unit tanh hidden layers and a 128-unit linear output layer, with separate two-dimensional heads for the mean and log standard deviation. Each critic has two 128-unit tanh layers and a scalar output.

We generate the action for trade execution as
\[
a=b\mathbf 1+(1-Ab)\mathrm{softmax}([L\tanh u;0]),\qquad u=\mu(s)+\sigma(s)\odot\epsilon
\]
and use $u=\mu(s)$ deterministically during evaluation. Given target weights $a_t$ projected onto the feasible set, we compute
\[
\tau_t^*=\|a_t-w_t\|_1/2,\qquad \nu_t^{\mathrm{cap}}=\min(1,\tau_{\max}/\max(\tau_t^*,10^{-12}))
\]
and take the larger of this interpolation fraction and the minimum fraction needed to restore the allocation constraints. We then compute
\[
\begin{aligned}
\widehat w_t&=w_t+\nu_t(a_t-w_t), & \tau_t&=\|\widehat w_t-w_t\|_1/2,\\
g_{t+1}&=\widehat w_t^\top G_{t+1}, & R_{t+1}^{\rm net}&=g_{t+1}(1-\kappa_c\tau_t)-1,\\
w_{t+1}&=\widehat w_t\odot G_{t+1}/g_{t+1}, & \sigma_t&=\sqrt{\widehat w_t^\top\Sigma_t\widehat w_t}.
\end{aligned}
\]
Risk is estimated from historical sample covariance. For 51D substitution, we select the recovered weights $v$ for the reference date that minimize $\|v-w_t\|_1/2$. To recover the snapshots, we match replay latent vectors to training dates within an L2 tolerance of $10^{-4}$ and exclude ambiguous matches. After deduplicating weights to six decimal places, we retain up to three distinct snapshots per date. If no snapshot exists, we skip substitution without searching for another date.
\subsection{Evaluation Metric Definitions}
Let $V_i=\prod_{j=1}^{i}(1+r_j)$, $V_0=1$, $n$ be the number of evaluation observations, $r_i$ the daily net simple return, $s_r$ its sample standard deviation, and $D_i=1-V_i/\max_{0\le j\le i}V_j$. We define the metrics as follows:
\[
\begin{aligned}
R&=V_n-1, & \mathrm{CAGR}&=V_n^{252/n}-1,\\
\mathrm{Sharpe}&=\sqrt{252}\,\bar r/s_r, & \mathrm{Sortino}&=\sqrt{252}\,\bar r/\sqrt{n^{-1}\sum_i\min(0,r_i)^2},\\
\mathrm{MDD}&=\max_i D_i, & \mathrm{MeanDD}&=n^{-1}\sum_i D_i,\\
\mathrm{Turnover}_{\mathrm{ann}}&=252n^{-1}\sum_i\tau_i.
\end{aligned}
\]
In performance tables, returns, CAGR, and drawdowns are expressed as percentages. Annualized turnover is one-way turnover expressed as a multiple per year. Ratios with near-zero denominators are treated as missing.
\clearpage
\section{Additional Analysis of Encoder Latent Spaces}
\setcounter{table}{0}\setcounter{figure}{0}
Tables~\ref{tab:B1} and \ref{tab:B2} report training-period diagnostics. P/U/N denote labels based on semantic similarity of the inputs. Table~\ref{tab:4} compares evaluation states and their retrieved training references using latent distances before Z-score normalization.
\begin{table}[H]
\centering
\caption{Distance ranges and within-group correlations for training pairs.}
\label{tab:B1}
\footnotesize
\setlength{\tabcolsep}{4pt}
\begin{adjustbox}{max width=\linewidth}
\begin{tabular}{lrrrrrrrrr}
\toprule
\textbf{Experiment} & \textbf{Encoder} & \textbf{Group} & \textbf{n} & \textbf{Min} & \textbf{Median} & \textbf{Mean} & \textbf{Max} & \textbf{Pearson} & \textbf{Spearman} \\
\midrule
2020 & F & Positive & 7553 & 1.2239 & 2.8864 & 2.9053 & 5.0343 & -0.3668 & -0.3430 \\
2020 & F & Unknown & 19797 & 1.5546 & 4.1297 & 4.3597 & 9.4564 & -0.7969 & -0.7899 \\
2020 & F & Negative & 4134 & 4.9068 & 8.3066 & 8.3234 & 10.0654 & -0.2093 & -0.1942 \\
2020 & Asset & Positive & 8420 & 1.1922 & 3.1054 & 3.1090 & 5.3293 & -0.7448 & -0.7417 \\
2020 & Asset & Unknown & 16525 & 2.4059 & 5.2692 & 5.3353 & 9.8963 & -0.8491 & -0.8594 \\
2020 & Asset & Negative & 6539 & 5.3440 & 8.2278 & 8.3299 & 11.1901 & -0.7821 & -0.7841 \\
2025 & F & Positive & 10867 & 0.7804 & 2.5349 & 2.5400 & 4.7802 & -0.5260 & -0.4942 \\
2025 & F & Unknown & 17365 & 1.1637 & 4.0444 & 4.1076 & 9.9059 & -0.8115 & -0.7836 \\
2025 & F & Negative & 3553 & 4.7361 & 8.4083 & 8.4940 & 10.0578 & 0.2379 & 0.3028 \\
2025 & Asset & Positive & 8856 & 1.2441 & 3.1761 & 3.1631 & 5.9565 & -0.7815 & -0.7742 \\
2025 & Asset & Unknown & 16690 & 2.7583 & 5.2246 & 5.3034 & 9.4155 & -0.8639 & -0.8726 \\
2025 & Asset & Negative & 6239 & 5.2686 & 8.0127 & 8.0864 & 10.9980 & -0.7652 & -0.7645 \\
\bottomrule
\end{tabular}
\end{adjustbox}

\end{table}
\begin{table}[H]
\centering
\caption{Best validation-loss epoch versus final epoch (no evaluation data used).}
\label{tab:B2}
\footnotesize
\setlength{\tabcolsep}{4pt}
\begin{adjustbox}{max width=\linewidth}
\begin{tabular}{lrrrrrrr}
\toprule
\textbf{Experiment} & \textbf{Encoder} & \textbf{Selected epoch} & \textbf{Train loss \ensuremath{\downarrow}} & \textbf{Validation loss \ensuremath{\downarrow}} & \textbf{Final epoch} & \textbf{Train loss \ensuremath{\downarrow}} & \textbf{Validation loss \ensuremath{\downarrow}} \\
\midrule
2020 & F & 131 & 0.37512 & 0.25165 & 150 & 0.36667 & 0.25259 \\
2020 & Asset & 167 & 0.63298 & 0.55541 & 200 & 0.61062 & 0.55728 \\
2025 & F & 123 & 0.35501 & 0.34534 & 150 & 0.34366 & 0.34607 \\
2025 & Asset & 118 & 0.68168 & 0.94557 & 200 & 0.61824 & 0.96663 \\
\bottomrule
\end{tabular}
\end{adjustbox}

\end{table}
\begin{table}[H]
\centering
\caption{Latent L2 distances between current and retrieved states with and without contrastive learning (main experiment).}
\label{tab:4}
\footnotesize
\setlength{\tabcolsep}{4pt}
\begin{adjustbox}{max width=\linewidth}
\begin{tabular}{lrrrrrrr}
\toprule
\textbf{Setting} & \textbf{Type} & \textbf{Mean NoCL} & \textbf{Mean CL} & \textbf{Reduction} & \textbf{P90 NoCL} & \textbf{P90 CL} & \textbf{Reduction} \\
\midrule
B3-S80 & F24 & 5.750 & 3.714 & 35.40\% & 7.346 & 4.965 & 32.41\% \\
B3-S80 & Asset24 & 3.008 & 2.501 & 16.85\% & 4.368 & 3.525 & 19.29\% \\
B3-S80 & Combined 48D & 6.574 & 4.533 & 31.05\% & 8.234 & 5.865 & 28.77\% \\
B3-S85 & F24 & 5.725 & 3.665 & 35.98\% & 7.272 & 4.847 & 33.34\% \\
B3-S85 & Asset24 & 2.869 & 2.394 & 16.55\% & 4.103 & 3.269 & 20.34\% \\
B3-S85 & Combined 48D & 6.479 & 4.429 & 31.65\% & 8.025 & 5.628 & 29.87\% \\
\bottomrule
\end{tabular}
\end{adjustbox}

\end{table}
\clearpage
\section{Performance by Policy Seed and Supplementary Summary}
\setcounter{table}{0}\setcounter{figure}{0}
In the tables, CL denotes CL Encoder + SAC (C); S80-48/S80-51 denote CL Encoder + Retrieval with an asset similarity floor of 80\% and 48D/51D substitution, and S85-48/S85-51 denote the corresponding settings with a floor of 85\%. Return, CAGR, MDD, and mean drawdown are percentages; turnover is an annualized multiple. Additional component-wise results for B and D are reported separately for 2020--2026. Fixed allocations provide a reference for the same historical trajectory.
\begin{table}[H]
\centering
\caption{Reference performance of fixed allocation (SPY/SHY/GLD: 30/60/10\%).}
\label{tab:C1}
\footnotesize
\setlength{\tabcolsep}{4pt}
\begin{adjustbox}{max width=\linewidth}
\begin{tabular}{lrrrrrrr}
\toprule
\textbf{Period} & \textbf{Return} & \textbf{CAGR} & \textbf{Sharpe} & \textbf{Sortino} & \textbf{MDD} & \textbf{Mean DD} & \textbf{Turnover} \\
\midrule
2020–2026 & 63.40 & 7.55 & 1.11 & 1.61 & 11.14 & 1.80 & 0.52 \\
2025–2026 & 19.31 & 10.67 & 1.66 & 2.56 & 5.03 & 0.67 & 0.49 \\
\bottomrule
\end{tabular}
\end{adjustbox}

\end{table}

\begin{table}[H]
\centering
\caption{2020--2026: seed-level results for CL Encoder + SAC.}
\label{tab:C2}
\footnotesize
\setlength{\tabcolsep}{4pt}
\begin{adjustbox}{max width=\linewidth}
\begin{tabular}{lrrrrrrr}
\toprule
\textbf{Seed} & \textbf{Return \ensuremath{\uparrow}} & \textbf{CAGR \ensuremath{\uparrow}} & \textbf{Sharpe \ensuremath{\uparrow}} & \textbf{Sortino \ensuremath{\uparrow}} & \textbf{MDD \ensuremath{\downarrow}} & \textbf{Mean DD \ensuremath{\downarrow}} & \textbf{Turnover \ensuremath{\downarrow}} \\
\midrule
1 & 118.196 & 12.269 & 1.020 & 1.460 & 20.041 & 2.515 & 11.594 \\
2 & 125.072 & 12.787 & 1.105 & 1.607 & 17.164 & 3.285 & 11.799 \\
7 & 82.132 & 9.300 & 0.763 & 1.067 & 22.063 & 4.123 & 11.326 \\
8 & 91.754 & 10.138 & 0.794 & 1.100 & 24.325 & 6.512 & 10.774 \\
11 & 96.673 & 10.553 & 0.824 & 1.165 & 17.761 & 4.093 & 11.183 \\
21 & 141.904 & 13.999 & 1.071 & 1.552 & 19.859 & 3.874 & 11.120 \\
34 & 84.211 & 9.484 & 0.765 & 1.064 & 20.757 & 4.086 & 11.883 \\
41 & 78.190 & 8.946 & 0.717 & 0.986 & 23.013 & 5.696 & 11.907 \\
42 & 104.527 & 11.197 & 0.884 & 1.250 & 20.619 & 3.873 & 12.108 \\
53 & 111.909 & 11.783 & 0.945 & 1.345 & 17.761 & 3.854 & 12.090 \\
55 & 102.829 & 11.059 & 0.918 & 1.291 & 19.693 & 4.144 & 11.709 \\
94 & 123.400 & 12.662 & 1.026 & 1.481 & 15.874 & 4.016 & 11.380 \\
\bottomrule
\end{tabular}
\end{adjustbox}

\end{table}
\begin{table}[H]
\centering
\caption{2020--2026: seed-level results for CL Encoder + Retrieval (80\% asset similarity floor, 48D substitution).}
\label{tab:C3}
\footnotesize
\setlength{\tabcolsep}{4pt}
\begin{adjustbox}{max width=\linewidth}
\begin{tabular}{lrrrrrrr}
\toprule
\textbf{Seed} & \textbf{Return \ensuremath{\uparrow}} & \textbf{CAGR \ensuremath{\uparrow}} & \textbf{Sharpe \ensuremath{\uparrow}} & \textbf{Sortino \ensuremath{\uparrow}} & \textbf{MDD \ensuremath{\downarrow}} & \textbf{Mean DD \ensuremath{\downarrow}} & \textbf{Turnover \ensuremath{\downarrow}} \\
\midrule
1 & 171.078 & 15.941 & 1.209 & 1.707 & 18.622 & 2.971 & 10.142 \\
2 & 156.342 & 14.984 & 1.230 & 1.799 & 14.644 & 2.702 & 10.976 \\
7 & 140.333 & 13.889 & 1.102 & 1.572 & 17.027 & 3.365 & 11.365 \\
8 & 102.901 & 11.065 & 0.871 & 1.217 & 22.424 & 5.613 & 10.613 \\
11 & 137.926 & 13.719 & 1.063 & 1.504 & 17.510 & 3.708 & 10.543 \\
21 & 121.705 & 12.535 & 0.953 & 1.358 & 20.796 & 3.510 & 11.430 \\
34 & 106.536 & 11.358 & 0.932 & 1.309 & 18.361 & 3.444 & 10.976 \\
41 & 133.680 & 13.416 & 1.022 & 1.431 & 19.873 & 3.793 & 10.815 \\
42 & 132.636 & 13.341 & 0.988 & 1.388 & 23.429 & 3.293 & 10.671 \\
53 & 147.426 & 14.382 & 1.180 & 1.695 & 17.210 & 3.547 & 11.680 \\
55 & 147.684 & 14.399 & 1.154 & 1.656 & 15.197 & 2.799 & 10.634 \\
94 & 173.567 & 16.098 & 1.261 & 1.834 & 14.314 & 2.850 & 11.357 \\
\bottomrule
\end{tabular}
\end{adjustbox}

\end{table}
\begin{table}[H]
\centering
\caption{2020--2026: seed-level results for CL Encoder + Retrieval (80\% asset similarity floor, 51D substitution).}
\label{tab:C4}
\footnotesize
\setlength{\tabcolsep}{4pt}
\begin{adjustbox}{max width=\linewidth}
\begin{tabular}{lrrrrrrr}
\toprule
\textbf{Seed} & \textbf{Return \ensuremath{\uparrow}} & \textbf{CAGR \ensuremath{\uparrow}} & \textbf{Sharpe \ensuremath{\uparrow}} & \textbf{Sortino \ensuremath{\uparrow}} & \textbf{MDD \ensuremath{\downarrow}} & \textbf{Mean DD \ensuremath{\downarrow}} & \textbf{Turnover \ensuremath{\downarrow}} \\
\midrule
1 & 169.441 & 15.837 & 1.176 & 1.662 & 19.242 & 2.904 & 9.822 \\
2 & 164.925 & 15.547 & 1.262 & 1.846 & 14.580 & 2.941 & 10.838 \\
7 & 154.710 & 14.875 & 1.163 & 1.675 & 16.835 & 3.006 & 10.794 \\
8 & 102.438 & 11.027 & 0.857 & 1.194 & 22.365 & 5.691 & 10.200 \\
11 & 142.885 & 14.068 & 1.076 & 1.526 & 17.799 & 3.741 & 10.214 \\
21 & 144.227 & 14.161 & 1.068 & 1.536 & 19.144 & 3.413 & 11.121 \\
34 & 102.800 & 11.057 & 0.877 & 1.230 & 20.899 & 4.123 & 10.606 \\
41 & 147.556 & 14.391 & 1.087 & 1.530 & 18.335 & 3.833 & 10.437 \\
42 & 132.333 & 13.319 & 0.975 & 1.371 & 24.366 & 3.233 & 10.448 \\
53 & 152.011 & 14.694 & 1.195 & 1.730 & 17.706 & 3.526 & 11.500 \\
55 & 167.046 & 15.684 & 1.241 & 1.791 & 15.259 & 2.637 & 10.459 \\
94 & 191.516 & 17.198 & 1.330 & 1.952 & 14.519 & 2.789 & 10.991 \\
\bottomrule
\end{tabular}
\end{adjustbox}

\end{table}
\begin{table}[H]
\centering
\caption{2020--2026: seed-level results for CL Encoder + Retrieval (85\% asset similarity floor, 48D substitution).}
\label{tab:C5}
\footnotesize
\setlength{\tabcolsep}{4pt}
\begin{adjustbox}{max width=\linewidth}
\begin{tabular}{lrrrrrrr}
\toprule
\textbf{Seed} & \textbf{Return \ensuremath{\uparrow}} & \textbf{CAGR \ensuremath{\uparrow}} & \textbf{Sharpe \ensuremath{\uparrow}} & \textbf{Sortino \ensuremath{\uparrow}} & \textbf{MDD \ensuremath{\downarrow}} & \textbf{Mean DD \ensuremath{\downarrow}} & \textbf{Turnover \ensuremath{\downarrow}} \\
\midrule
1 & 165.043 & 15.555 & 1.190 & 1.679 & 18.626 & 2.777 & 10.153 \\
2 & 163.861 & 15.478 & 1.279 & 1.875 & 14.644 & 2.693 & 10.893 \\
7 & 149.277 & 14.508 & 1.146 & 1.641 & 16.546 & 3.156 & 11.391 \\
8 & 104.547 & 11.198 & 0.880 & 1.228 & 22.339 & 5.543 & 10.553 \\
11 & 124.267 & 12.727 & 0.995 & 1.401 & 17.401 & 3.904 & 10.620 \\
21 & 119.457 & 12.365 & 0.942 & 1.338 & 20.796 & 3.739 & 11.336 \\
34 & 104.922 & 11.228 & 0.919 & 1.289 & 18.867 & 3.507 & 11.071 \\
41 & 136.739 & 13.635 & 1.036 & 1.450 & 19.873 & 3.985 & 10.780 \\
42 & 139.330 & 13.819 & 1.018 & 1.434 & 23.244 & 3.190 & 10.794 \\
53 & 146.826 & 14.341 & 1.167 & 1.677 & 18.015 & 3.530 & 11.713 \\
55 & 138.893 & 13.788 & 1.107 & 1.581 & 16.267 & 3.040 & 10.780 \\
94 & 177.060 & 16.317 & 1.277 & 1.857 & 13.562 & 2.724 & 11.479 \\
\bottomrule
\end{tabular}
\end{adjustbox}

\end{table}
\begin{table}[H]
\centering
\caption{2020--2026: seed-level results for CL Encoder + Retrieval (85\% asset similarity floor, 51D substitution).}
\label{tab:C6}
\footnotesize
\setlength{\tabcolsep}{4pt}
\begin{adjustbox}{max width=\linewidth}
\begin{tabular}{lrrrrrrr}
\toprule
\textbf{Seed} & \textbf{Return \ensuremath{\uparrow}} & \textbf{CAGR \ensuremath{\uparrow}} & \textbf{Sharpe \ensuremath{\uparrow}} & \textbf{Sortino \ensuremath{\uparrow}} & \textbf{MDD \ensuremath{\downarrow}} & \textbf{Mean DD \ensuremath{\downarrow}} & \textbf{Turnover \ensuremath{\downarrow}} \\
\midrule
1 & 164.165 & 15.498 & 1.162 & 1.642 & 18.683 & 2.729 & 9.869 \\
2 & 177.340 & 16.335 & 1.341 & 1.976 & 14.899 & 2.731 & 10.739 \\
7 & 153.501 & 14.794 & 1.163 & 1.674 & 16.372 & 2.997 & 10.887 \\
8 & 104.723 & 11.212 & 0.869 & 1.212 & 22.379 & 5.669 & 10.190 \\
11 & 130.258 & 13.168 & 1.014 & 1.433 & 17.345 & 3.911 & 10.317 \\
21 & 136.626 & 13.627 & 1.033 & 1.480 & 19.144 & 3.773 & 11.106 \\
34 & 97.146 & 10.592 & 0.844 & 1.180 & 21.394 & 4.304 & 10.780 \\
41 & 150.581 & 14.597 & 1.100 & 1.548 & 18.335 & 3.924 & 10.433 \\
42 & 139.130 & 13.805 & 1.004 & 1.415 & 24.133 & 3.183 & 10.590 \\
53 & 148.875 & 14.481 & 1.178 & 1.702 & 18.269 & 3.625 & 11.553 \\
55 & 166.832 & 15.670 & 1.239 & 1.784 & 16.182 & 2.811 & 10.617 \\
94 & 188.783 & 17.034 & 1.317 & 1.925 & 14.194 & 2.749 & 11.144 \\
\bottomrule
\end{tabular}
\end{adjustbox}

\end{table}
\begin{table}[H]
\centering
\caption{2020--2026: seed-level investment performance for B1 (Raw SAC).}
\label{tab:C7}
\footnotesize
\setlength{\tabcolsep}{4pt}
\begin{adjustbox}{max width=\linewidth}
\begin{tabular}{lrrrrrrr}
\toprule
\textbf{Seed} & \textbf{Return \ensuremath{\uparrow}} & \textbf{CAGR \ensuremath{\uparrow}} & \textbf{Sharpe \ensuremath{\uparrow}} & \textbf{Sortino \ensuremath{\uparrow}} & \textbf{MDD \ensuremath{\downarrow}} & \textbf{Mean DD \ensuremath{\downarrow}} & \textbf{Turnover \ensuremath{\downarrow}} \\
\midrule
1 & 91.5918 & 10.1242 & 0.8702 & 1.2401 & 18.8466 & 4.4335 & 11.8866 \\
2 & 113.7210 & 11.9241 & 1.0019 & 1.4443 & 20.6633 & 4.7524 & 12.1399 \\
7 & 59.9197 & 7.2120 & 0.6518 & 0.9320 & 17.3283 & 4.3604 & 12.2701 \\
8 & 77.2618 & 8.8617 & 0.7374 & 1.0403 & 20.4033 & 5.3513 & 11.3007 \\
11 & 104.4469 & 11.1901 & 0.9597 & 1.3897 & 18.5784 & 3.4622 & 12.1361 \\
21 & 82.6835 & 9.3493 & 0.7605 & 1.0719 & 21.2109 & 5.2572 & 11.6101 \\
34 & 119.4700 & 12.3657 & 0.9840 & 1.3990 & 18.1037 & 3.9666 & 11.5369 \\
41 & 74.7020 & 8.6271 & 0.7344 & 1.0552 & 21.2482 & 5.2460 & 11.9870 \\
42 & 73.5647 & 8.5219 & 0.7399 & 1.0414 & 19.2186 & 4.4928 & 12.1667 \\
53 & 105.6853 & 11.2897 & 0.9628 & 1.3995 & 15.0667 & 3.0111 & 11.9379 \\
55 & 71.7634 & 8.3541 & 0.6995 & 0.9907 & 21.1488 & 5.3214 & 11.4864 \\
94 & 99.9963 & 10.8277 & 0.8617 & 1.2308 & 21.1180 & 5.5167 & 12.0589 \\
\bottomrule
\end{tabular}
\end{adjustbox}

\end{table}
\begin{table}[H]
\centering
\caption{2025--2026: seed-level results for CL Encoder + SAC.}
\label{tab:C8}
\footnotesize
\setlength{\tabcolsep}{4pt}
\begin{adjustbox}{max width=\linewidth}
\begin{tabular}{lrrrrrrr}
\toprule
\textbf{Seed} & \textbf{Return \ensuremath{\uparrow}} & \textbf{CAGR \ensuremath{\uparrow}} & \textbf{Sharpe \ensuremath{\uparrow}} & \textbf{Sortino \ensuremath{\uparrow}} & \textbf{MDD \ensuremath{\downarrow}} & \textbf{Mean DD \ensuremath{\downarrow}} & \textbf{Turnover \ensuremath{\downarrow}} \\
\midrule
1 & 54.211 & 28.228 & 1.880 & 2.738 & 11.862 & 3.390 & 11.573 \\
2 & 47.510 & 25.000 & 1.861 & 2.740 & 10.289 & 2.403 & 11.295 \\
7 & 35.283 & 18.943 & 1.659 & 2.466 & 7.374 & 2.062 & 12.230 \\
8 & 38.135 & 20.375 & 1.488 & 2.107 & 10.562 & 2.982 & 11.460 \\
11 & 32.407 & 17.485 & 1.498 & 2.293 & 6.970 & 1.712 & 12.246 \\
21 & 53.030 & 27.664 & 1.694 & 2.483 & 13.307 & 2.733 & 10.922 \\
34 & 48.119 & 25.296 & 2.195 & 3.462 & 6.717 & 1.193 & 11.912 \\
41 & 38.416 & 20.516 & 1.763 & 2.542 & 9.080 & 2.128 & 12.464 \\
42 & 17.014 & 9.439 & 0.730 & 1.057 & 12.649 & 3.047 & 12.134 \\
53 & 32.381 & 17.471 & 1.141 & 1.645 & 12.374 & 3.597 & 12.093 \\
55 & 30.305 & 16.410 & 1.351 & 1.986 & 10.769 & 2.573 & 11.627 \\
94 & 40.327 & 21.469 & 2.100 & 3.195 & 7.063 & 1.620 & 12.031 \\
\bottomrule
\end{tabular}
\end{adjustbox}

\end{table}
\begin{table}[H]
\centering
\caption{2025--2026: seed-level results for CL Encoder + Retrieval (80\% asset similarity floor, 48D substitution).}
\label{tab:C9}
\footnotesize
\setlength{\tabcolsep}{4pt}
\begin{adjustbox}{max width=\linewidth}
\begin{tabular}{lrrrrrrr}
\toprule
\textbf{Seed} & \textbf{Return \ensuremath{\uparrow}} & \textbf{CAGR \ensuremath{\uparrow}} & \textbf{Sharpe \ensuremath{\uparrow}} & \textbf{Sortino \ensuremath{\uparrow}} & \textbf{MDD \ensuremath{\downarrow}} & \textbf{Mean DD \ensuremath{\downarrow}} & \textbf{Turnover \ensuremath{\downarrow}} \\
\midrule
1 & 46.284 & 24.402 & 1.826 & 2.722 & 8.593 & 1.887 & 11.035 \\
2 & 50.458 & 26.427 & 1.866 & 2.896 & 8.252 & 1.707 & 10.514 \\
7 & 39.436 & 21.025 & 1.597 & 2.321 & 10.834 & 2.443 & 11.048 \\
8 & 54.282 & 28.262 & 2.100 & 3.115 & 9.197 & 2.143 & 10.986 \\
11 & 42.276 & 22.434 & 1.808 & 2.754 & 8.200 & 1.821 & 11.169 \\
21 & 37.939 & 20.277 & 1.507 & 2.244 & 10.436 & 2.232 & 11.686 \\
34 & 50.097 & 26.254 & 2.019 & 3.134 & 8.620 & 1.565 & 9.872 \\
41 & 42.646 & 22.617 & 1.798 & 2.719 & 8.132 & 2.028 & 10.766 \\
42 & 42.252 & 22.422 & 1.777 & 2.631 & 9.202 & 2.150 & 11.051 \\
53 & 45.291 & 23.917 & 1.594 & 2.341 & 12.539 & 3.378 & 11.100 \\
55 & 37.349 & 19.982 & 1.606 & 2.378 & 8.457 & 2.084 & 11.323 \\
94 & 38.094 & 20.355 & 1.505 & 2.218 & 9.073 & 2.359 & 11.511 \\
\bottomrule
\end{tabular}
\end{adjustbox}

\end{table}
\begin{table}[H]
\centering
\caption{2025--2026: seed-level results for CL Encoder + Retrieval (80\% asset similarity floor, 51D substitution).}
\label{tab:C10}
\footnotesize
\setlength{\tabcolsep}{4pt}
\begin{adjustbox}{max width=\linewidth}
\begin{tabular}{lrrrrrrr}
\toprule
\textbf{Seed} & \textbf{Return \ensuremath{\uparrow}} & \textbf{CAGR \ensuremath{\uparrow}} & \textbf{Sharpe \ensuremath{\uparrow}} & \textbf{Sortino \ensuremath{\uparrow}} & \textbf{MDD \ensuremath{\downarrow}} & \textbf{Mean DD \ensuremath{\downarrow}} & \textbf{Turnover \ensuremath{\downarrow}} \\
\midrule
1 & 46.864 & 24.685 & 1.878 & 2.841 & 7.795 & 1.779 & 10.698 \\
2 & 47.264 & 24.880 & 1.781 & 2.761 & 8.523 & 1.793 & 9.647 \\
7 & 36.232 & 19.421 & 1.497 & 2.177 & 10.697 & 2.358 & 10.748 \\
8 & 58.627 & 30.323 & 2.271 & 3.447 & 8.412 & 1.817 & 10.248 \\
11 & 39.326 & 20.970 & 1.665 & 2.504 & 8.482 & 1.925 & 10.568 \\
21 & 36.097 & 19.353 & 1.458 & 2.173 & 10.339 & 2.261 & 10.717 \\
34 & 53.830 & 28.047 & 2.149 & 3.342 & 8.614 & 1.561 & 9.478 \\
41 & 43.109 & 22.845 & 1.826 & 2.756 & 8.371 & 1.865 & 10.131 \\
42 & 41.536 & 22.068 & 1.798 & 2.700 & 8.242 & 1.825 & 10.769 \\
53 & 42.758 & 22.672 & 1.515 & 2.236 & 12.661 & 3.471 & 10.902 \\
55 & 38.681 & 20.649 & 1.661 & 2.485 & 8.610 & 1.986 & 10.899 \\
94 & 40.647 & 21.627 & 1.634 & 2.445 & 8.211 & 2.074 & 10.957 \\
\bottomrule
\end{tabular}
\end{adjustbox}

\end{table}
\begin{table}[H]
\centering
\caption{2025--2026: seed-level results for CL Encoder + Retrieval (85\% asset similarity floor, 48D substitution).}
\label{tab:C11}
\footnotesize
\setlength{\tabcolsep}{4pt}
\begin{adjustbox}{max width=\linewidth}
\begin{tabular}{lrrrrrrr}
\toprule
\textbf{Seed} & \textbf{Return \ensuremath{\uparrow}} & \textbf{CAGR \ensuremath{\uparrow}} & \textbf{Sharpe \ensuremath{\uparrow}} & \textbf{Sortino \ensuremath{\uparrow}} & \textbf{MDD \ensuremath{\downarrow}} & \textbf{Mean DD \ensuremath{\downarrow}} & \textbf{Turnover \ensuremath{\downarrow}} \\
\midrule
1 & 45.915 & 24.222 & 1.831 & 2.761 & 7.255 & 1.813 & 11.087 \\
2 & 51.209 & 26.789 & 1.881 & 2.924 & 8.623 & 1.699 & 10.633 \\
7 & 43.415 & 22.996 & 1.763 & 2.610 & 8.419 & 1.902 & 11.090 \\
8 & 50.159 & 26.283 & 1.996 & 2.957 & 8.783 & 2.495 & 11.030 \\
11 & 42.895 & 22.740 & 1.840 & 2.814 & 8.338 & 1.791 & 11.354 \\
21 & 38.028 & 20.322 & 1.494 & 2.230 & 10.141 & 2.176 & 11.541 \\
34 & 48.085 & 25.279 & 1.963 & 3.041 & 8.124 & 1.577 & 10.367 \\
41 & 40.019 & 21.315 & 1.745 & 2.638 & 7.672 & 1.979 & 10.886 \\
42 & 37.804 & 20.210 & 1.592 & 2.338 & 9.567 & 2.750 & 11.243 \\
53 & 49.847 & 26.133 & 1.765 & 2.632 & 10.627 & 2.701 & 11.101 \\
55 & 37.217 & 19.916 & 1.589 & 2.365 & 8.409 & 2.089 & 11.392 \\
94 & 42.623 & 22.605 & 1.696 & 2.548 & 7.565 & 2.092 & 11.489 \\
\bottomrule
\end{tabular}
\end{adjustbox}

\end{table}
\begin{table}[H]
\centering
\caption{2025--2026: seed-level results for CL Encoder + Retrieval (85\% asset similarity floor, 51D substitution).}
\label{tab:C12}
\footnotesize
\setlength{\tabcolsep}{4pt}
\begin{adjustbox}{max width=\linewidth}
\begin{tabular}{lrrrrrrr}
\toprule
\textbf{Seed} & \textbf{Return \ensuremath{\uparrow}} & \textbf{CAGR \ensuremath{\uparrow}} & \textbf{Sharpe \ensuremath{\uparrow}} & \textbf{Sortino \ensuremath{\uparrow}} & \textbf{MDD \ensuremath{\downarrow}} & \textbf{Mean DD \ensuremath{\downarrow}} & \textbf{Turnover \ensuremath{\downarrow}} \\
\midrule
1 & 44.160 & 23.362 & 1.801 & 2.733 & 7.281 & 1.823 & 10.847 \\
2 & 46.426 & 24.472 & 1.746 & 2.705 & 8.650 & 1.892 & 9.922 \\
7 & 40.346 & 21.478 & 1.676 & 2.482 & 8.236 & 1.899 & 10.766 \\
8 & 52.273 & 27.301 & 2.107 & 3.166 & 8.302 & 2.234 & 10.527 \\
11 & 38.890 & 20.753 & 1.656 & 2.494 & 8.831 & 1.952 & 10.872 \\
21 & 35.408 & 19.006 & 1.414 & 2.111 & 10.378 & 2.240 & 10.753 \\
34 & 51.328 & 26.847 & 2.085 & 3.230 & 8.104 & 1.563 & 10.167 \\
41 & 39.509 & 21.062 & 1.750 & 2.635 & 7.281 & 1.903 & 10.523 \\
42 & 36.310 & 19.460 & 1.570 & 2.337 & 8.553 & 2.324 & 11.047 \\
53 & 48.003 & 25.239 & 1.705 & 2.561 & 10.365 & 2.737 & 10.946 \\
55 & 37.134 & 19.874 & 1.581 & 2.361 & 8.660 & 2.210 & 10.952 \\
94 & 45.483 & 24.011 & 1.843 & 2.799 & 7.253 & 1.839 & 10.980 \\
\bottomrule
\end{tabular}
\end{adjustbox}

\end{table}
\begin{table}[H]
\centering
\caption{2025--2026: seed-level investment performance for B1 (Raw SAC).}
\label{tab:C13}
\footnotesize
\setlength{\tabcolsep}{4pt}
\begin{adjustbox}{max width=\linewidth}
\begin{tabular}{lrrrrrrr}
\toprule
\textbf{Seed} & \textbf{Return \ensuremath{\uparrow}} & \textbf{CAGR \ensuremath{\uparrow}} & \textbf{Sharpe \ensuremath{\uparrow}} & \textbf{Sortino \ensuremath{\uparrow}} & \textbf{MDD \ensuremath{\downarrow}} & \textbf{Mean DD \ensuremath{\downarrow}} & \textbf{Turnover \ensuremath{\downarrow}} \\
\midrule
1 & 31.7137 & 17.1310 & 1.2864 & 1.8926 & 8.8037 & 1.9689 & 12.4674 \\
2 & 23.3720 & 12.8135 & 0.9483 & 1.4125 & 13.2216 & 2.4643 & 11.9583 \\
7 & 45.5903 & 24.0633 & 1.6082 & 2.3654 & 10.9485 & 2.2489 & 12.3301 \\
8 & 52.5483 & 27.4329 & 1.8090 & 2.7298 & 9.8276 & 1.7647 & 12.2262 \\
11 & 40.4255 & 21.5175 & 1.3222 & 1.8984 & 13.7975 & 3.5781 & 12.2901 \\
21 & 32.3850 & 17.4733 & 1.2825 & 1.8703 & 9.2915 & 1.8172 & 12.4162 \\
34 & 39.0327 & 20.8241 & 1.3763 & 1.9981 & 12.4396 & 3.2152 & 12.3794 \\
41 & 37.1198 & 19.8671 & 1.5364 & 2.2635 & 8.4426 & 1.7287 & 12.3904 \\
42 & 38.1824 & 20.3994 & 1.5118 & 2.2370 & 10.3759 & 2.1224 & 12.4480 \\
53 & 37.0649 & 19.8395 & 1.3886 & 1.9751 & 11.3361 & 1.9463 & 12.4441 \\
55 & 36.0948 & 19.3519 & 1.3917 & 2.0050 & 9.2594 & 1.9821 & 12.4884 \\
94 & 31.9284 & 17.2406 & 1.3019 & 1.8382 & 12.2755 & 2.5913 & 12.5275 \\
\bottomrule
\end{tabular}
\end{adjustbox}

\end{table}
\begin{table}[H]
\centering
\caption{Paired Sharpe-ratio sign-flip tests for individual retrieval settings with within-period BH correction.}
\label{tab:C14}
\footnotesize
\setlength{\tabcolsep}{4pt}
\begin{adjustbox}{max width=\linewidth}
\begin{tabular}{lrrr}
\toprule
\textbf{Experiment} & \textbf{Setting} & \textbf{Unadjusted p} & \textbf{BH-adjusted p} \\
\midrule
2020 & S80-48 & 0.001953 & 0.001953 \\
2020 & S80-51 & 0.000977 & 0.001953 \\
2020 & S85-48 & 0.001465 & 0.001953 \\
2020 & S85-51 & 0.000977 & 0.001953 \\
2025 & S80-48 & 0.300781 & 0.300781 \\
2025 & S80-51 & 0.280762 & 0.300781 \\
2025 & S85-48 & 0.199707 & 0.300781 \\
2025 & S85-51 & 0.239258 & 0.300781 \\
\bottomrule
\end{tabular}
\end{adjustbox}

\end{table}
\begin{table}[H]
\centering
\caption{2020--2026: seed-level results for B (NoCL Encoder + SAC).}
\label{tab:C15}
\footnotesize
\setlength{\tabcolsep}{4pt}
\begin{adjustbox}{max width=\linewidth}
\begin{tabular}{lrrrrrrr}
\toprule
\textbf{Seed} & \textbf{Return \ensuremath{\uparrow}} & \textbf{CAGR \ensuremath{\uparrow}} & \textbf{Sharpe \ensuremath{\uparrow}} & \textbf{Sortino \ensuremath{\uparrow}} & \textbf{MDD \ensuremath{\downarrow}} & \textbf{Mean DD \ensuremath{\downarrow}} & \textbf{Turnover \ensuremath{\downarrow}} \\
\midrule
1 & 119.9538 & 12.4024 & 1.0157 & 1.4678 & 15.2480 & 2.8166 & 12.1222 \\
2 & 108.5344 & 11.5170 & 0.9939 & 1.4030 & 19.7887 & 2.2475 & 12.2715 \\
7 & 159.3859 & 15.1854 & 1.1624 & 1.6521 & 15.8422 & 2.7627 & 12.0440 \\
8 & 123.3222 & 12.6560 & 1.0014 & 1.4234 & 20.1752 & 2.9867 & 12.3900 \\
11 & 114.0347 & 11.9485 & 1.0219 & 1.4707 & 16.2415 & 2.7004 & 12.1819 \\
21 & 80.7694 & 9.1786 & 0.7295 & 1.0046 & 20.8182 & 4.7370 & 12.1071 \\
34 & 135.4412 & 13.5425 & 1.0801 & 1.5361 & 19.8772 & 3.7389 & 11.6966 \\
41 & 85.1757 & 9.5693 & 0.8026 & 1.1193 & 20.5884 & 3.9685 & 12.2213 \\
42 & 146.1902 & 14.2969 & 1.0799 & 1.5157 & 22.9687 & 3.0240 & 11.9999 \\
53 & 115.0222 & 12.0250 & 0.9650 & 1.3770 & 17.3672 & 2.7426 & 12.0387 \\
55 & 97.6795 & 10.6363 & 0.8659 & 1.2148 & 19.9151 & 3.3498 & 12.3019 \\
94 & 126.1626 & 12.8674 & 1.0243 & 1.4737 & 16.7105 & 2.9810 & 12.2164 \\
\bottomrule
\end{tabular}
\end{adjustbox}

\end{table}
\begin{table}[H]
\centering
\caption{2020--2026: seed-level results for D (NoCL + Retrieval, mean over four settings).}
\label{tab:C16}
\footnotesize
\setlength{\tabcolsep}{4pt}
\begin{adjustbox}{max width=\linewidth}
\begin{tabular}{lrrrrrrr}
\toprule
\textbf{Seed} & \textbf{Return \ensuremath{\uparrow}} & \textbf{CAGR \ensuremath{\uparrow}} & \textbf{Sharpe \ensuremath{\uparrow}} & \textbf{Sortino \ensuremath{\uparrow}} & \textbf{MDD \ensuremath{\downarrow}} & \textbf{Mean DD \ensuremath{\downarrow}} & \textbf{Turnover \ensuremath{\downarrow}} \\
\midrule
1 & 140.9754 & 13.9250 & 1.0333 & 1.4568 & 20.7604 & 3.0656 & 10.7030 \\
2 & 175.9721 & 16.2485 & 1.2743 & 1.8354 & 17.3405 & 2.4010 & 11.0517 \\
7 & 136.2190 & 13.5899 & 1.0370 & 1.4675 & 19.1181 & 2.7823 & 11.4267 \\
8 & 125.8731 & 12.8427 & 0.9503 & 1.3417 & 23.0479 & 3.3790 & 11.0811 \\
11 & 124.5764 & 12.7443 & 0.9460 & 1.3440 & 21.1584 & 3.0200 & 11.0701 \\
21 & 111.9548 & 11.7861 & 0.8868 & 1.2387 & 21.2216 & 3.7993 & 11.1717 \\
34 & 123.8183 & 12.6880 & 0.9590 & 1.3626 & 20.1208 & 2.9438 & 11.4263 \\
41 & 127.7719 & 12.9803 & 0.9749 & 1.3799 & 21.3118 & 3.3324 & 10.6882 \\
42 & 128.9020 & 13.0656 & 0.9946 & 1.4018 & 21.6677 & 2.5894 & 11.0620 \\
53 & 153.8437 & 14.8161 & 1.1127 & 1.5948 & 20.6027 & 2.4160 & 11.4885 \\
55 & 130.3933 & 13.1768 & 1.0210 & 1.4711 & 19.3135 & 3.0635 & 11.0986 \\
94 & 122.3516 & 12.5779 & 0.9427 & 1.3403 & 20.9888 & 3.1738 & 11.9197 \\
\bottomrule
\end{tabular}
\end{adjustbox}

\end{table}
\begin{table}[H]
\centering
\caption{Out-of-sample investment performance in the supplementary experiment (2025--2026). Mean and sample standard deviation.}
\label{tab:6}
\footnotesize
\setlength{\tabcolsep}{4pt}
\begin{adjustbox}{max width=\linewidth}
\begin{tabular}{lrrrrrrr}
\toprule
\textbf{Model} & \textbf{Return \ensuremath{\uparrow}} & \textbf{CAGR \ensuremath{\uparrow}} & \textbf{Sharpe \ensuremath{\uparrow}} & \textbf{Sortino \ensuremath{\uparrow}} & \textbf{MDD \ensuremath{\downarrow}} & \textbf{Mean DD \ensuremath{\downarrow}} & \textbf{Turnover \ensuremath{\downarrow}} \\
\midrule
A: B1 (Raw SAC) & 37.12 \ensuremath{\pm} 7.35 & 19.83 \ensuremath{\pm} 3.68 & 1.40 \ensuremath{\pm} 0.21 & 2.04 \ensuremath{\pm} 0.33 & 10.83 \ensuremath{\pm} 1.79 & 2.29 \ensuremath{\pm} 0.59 & 12.36 \ensuremath{\pm} 0.15 \\
C: CL Encoder + SAC & 38.93 \ensuremath{\pm} 10.65 & 20.69 \ensuremath{\pm} 5.35 & 1.61 \ensuremath{\pm} 0.41 & 2.39 \ensuremath{\pm} 0.65 & 9.92 \ensuremath{\pm} 2.42 & 2.45 \ensuremath{\pm} 0.74 & 11.83 \ensuremath{\pm} 0.46 \\
CL + Retrieval S80-48 & 43.87 \ensuremath{\pm} 5.53 & 23.20 \ensuremath{\pm} 2.71 & 1.75 \ensuremath{\pm} 0.19 & 2.62 \ensuremath{\pm} 0.32 & 9.29 \ensuremath{\pm} 1.33 & 2.15 \ensuremath{\pm} 0.47 & 11.01 \ensuremath{\pm} 0.47 \\
CL + Retrieval S80-51 & 43.75 \ensuremath{\pm} 6.88 & 23.13 \ensuremath{\pm} 3.36 & 1.76 \ensuremath{\pm} 0.25 & 2.66 \ensuremath{\pm} 0.41 & 9.08 \ensuremath{\pm} 1.42 & 2.06 \ensuremath{\pm} 0.50 & 10.48 \ensuremath{\pm} 0.50 \\
CL + Retrieval S85-48 & 43.93 \ensuremath{\pm} 5.08 & 23.23 \ensuremath{\pm} 2.50 & 1.76 \ensuremath{\pm} 0.15 & 2.65 \ensuremath{\pm} 0.26 & 8.63 \ensuremath{\pm} 1.02 & 2.09 \ensuremath{\pm} 0.38 & 11.10 \ensuremath{\pm} 0.35 \\
CL + Retrieval S85-51 & 42.94 \ensuremath{\pm} 5.82 & 22.74 \ensuremath{\pm} 2.86 & 1.74 \ensuremath{\pm} 0.20 & 2.63 \ensuremath{\pm} 0.33 & 8.49 \ensuremath{\pm} 1.04 & 2.05 \ensuremath{\pm} 0.31 & 10.69 \ensuremath{\pm} 0.35 \\
\bottomrule
\end{tabular}
\end{adjustbox}
\par\vspace{2pt}{\scriptsize Units and baseline conventions follow Table~\ref{tab:1}. Appendix C reports seed-level results.}
\end{table}
\clearpage
\section{Additional Performance Diagnostics}
\setcounter{table}{0}\setcounter{figure}{0}
Changes in returns and drawdowns are expressed in percentage points; positive changes in drawdowns denote reductions. $n^+$ is the number of improved seeds out of 12, and $d_z$ is the mean paired difference divided by its sample standard deviation. CI denotes an individual 95\% confidence interval based on the paired $t$-test; $q_{45}$ is the BH-adjusted value across all 45 tests in the main-text table. $p_W$ is the unadjusted two-sided Wilcoxon signed-rank $p$-value.
\begin{table}[H]
\centering
\caption{Equal-weight summary over four retrieval settings: means and averages of cross-seed standard deviations.}
\label{tab:D1}
\footnotesize
\setlength{\tabcolsep}{4pt}
\begin{adjustbox}{max width=\linewidth}
\begin{tabular}{lrrrrrrr}
\toprule
\textbf{Experiment} & \textbf{Metric} & \textbf{CL Mean} & \textbf{Ours mean} & \textbf{\ensuremath{\Delta} Mean} & \textbf{CL SD \ensuremath{\downarrow}} & \textbf{Ours SD \ensuremath{\downarrow}} & \textbf{\ensuremath{\Delta} SD \ensuremath{\downarrow}} \\
\midrule
2020 & Return & 105.066 & 143.164 & +36.26\% & 19.653 & 24.621 & +25.28\% \\
 & CAGR & 11.181 & 14.016 & +25.35\% & 1.572 & 1.743 & +10.88\% \\
 & Sharpe & 0.903 & 1.094 & +21.15\% & 0.132 & 0.143 & +8.28\% \\
 & Sortino & 1.281 & 1.561 & +21.90\% & 0.209 & 0.226 & +7.92\% \\
 & MDD & 19.911 & 18.374 & -7.72\% & 2.488 & 2.970 & +19.36\% \\
 & Mean DD & 4.173 & 3.492 & -16.31\% & 1.029 & 0.814 & -20.86\% \\
 & Turnover & 11.573 & 10.800 & -6.67\% & 0.418 & 0.454 & +8.46\% \\
2025 & Return & 38.928 & 43.622 & +12.06\% & 10.646 & 5.827 & -45.27\% \\
 & CAGR & 20.691 & 23.075 & +11.52\% & 5.348 & 2.855 & -46.60\% \\
 & Sharpe & 1.613 & 1.755 & +8.76\% & 0.409 & 0.199 & -51.39\% \\
 & Sortino & 2.393 & 2.642 & +10.41\% & 0.651 & 0.330 & -49.28\% \\
 & MDD & 9.918 & 8.873 & -10.54\% & 2.418 & 1.205 & -50.15\% \\
 & Mean DD & 2.453 & 2.087 & -14.92\% & 0.739 & 0.413 & -44.08\% \\
 & Turnover & 11.832 & 10.820 & -8.56\% & 0.457 & 0.416 & -9.06\% \\
\bottomrule
\end{tabular}
\end{adjustbox}

\end{table}
\begin{table}[H]
\centering
\caption{Range of seed-level cumulative returns and counts of paired improvements relative to CL Encoder + SAC.}
\label{tab:D2}
\footnotesize
\setlength{\tabcolsep}{4pt}
\begin{adjustbox}{max width=\linewidth}
\begin{tabular}{lrrrrrrrrrr}
\toprule
\textbf{Experiment} & \textbf{Setting} & \textbf{Min \ensuremath{\uparrow}} & \textbf{Median \ensuremath{\uparrow}} & \textbf{Max \ensuremath{\uparrow}} & \textbf{SD \ensuremath{\downarrow}} & \textbf{Return \ensuremath{\uparrow}} & \textbf{Sharpe \ensuremath{\uparrow}} & \textbf{Sortino \ensuremath{\uparrow}} & \textbf{MDD \ensuremath{\uparrow}} & \textbf{All four \ensuremath{\uparrow}} \\
\midrule
2020 & CL & 78.19 & 103.68 & 141.90 & 19.65 & – & – & – & – & – \\
 & S80-48 & 102.90 & 139.13 & 173.57 & 22.15 & 11/12 & 11/12 & 11/12 & 10/12 & 10/12 \\
 & S80-51 & 102.44 & 149.78 & 191.52 & 26.05 & 12/12 & 11/12 & 11/12 & 9/12 & 8/12 \\
 & S85-48 & 104.55 & 139.11 & 177.06 & 23.09 & 11/12 & 11/12 & 11/12 & 9/12 & 9/12 \\
 & S85-51 & 97.15 & 149.73 & 188.78 & 27.19 & 11/12 & 11/12 & 11/12 & 9/12 & 8/12 \\
2025 & CL & 17.01 & 38.28 & 54.21 & 10.65 & – & – & – & – & – \\
 & S80-48 & 37.35 & 42.46 & 54.28 & 5.53 & 9/12 & 7/12 & 7/12 & 7/12 & 5/12 \\
 & S80-51 & 36.10 & 42.15 & 58.63 & 6.88 & 9/12 & 6/12 & 8/12 & 7/12 & 4/12 \\
 & S85-48 & 37.22 & 43.15 & 51.21 & 5.08 & 9/12 & 7/12 & 9/12 & 8/12 & 5/12 \\
 & S85-51 & 35.41 & 42.25 & 52.27 & 5.82 & 9/12 & 6/12 & 7/12 & 8/12 & 4/12 \\
\bottomrule
\end{tabular}
\end{adjustbox}

\end{table}
\begin{table}[H]
\centering
\caption{Paired differences between the mean Sharpe ratio over four retrieval settings and the baseline: two-sided exact sign-flip test.}
\label{tab:D3}
\footnotesize
\setlength{\tabcolsep}{4pt}
\begin{adjustbox}{max width=\linewidth}
\begin{tabular}{lrrrrrr}
\toprule
\textbf{Experiment} & \textbf{K} & \textbf{Mean \ensuremath{\Delta} \ensuremath{\uparrow}} & \textbf{SD} & \textbf{Median \ensuremath{\uparrow}} & \textbf{Improved seeds \ensuremath{\uparrow}} & \textbf{p} \\
\midrule
2020 & 12 & 0.1909 & 0.1235 & 0.1927 & 11/12 & 0.000977 \\
2025 & 12 & 0.1414 & 0.3943 & -0.0047 & 6/12 & 0.240234 \\
\bottomrule
\end{tabular}
\end{adjustbox}

\end{table}

\begin{table}[H]
\centering
\caption{Equal-weight means over two asset similarity floors by substitution scope. The final column reports mean cross-seed return SD.}
\label{tab:D4}
\footnotesize
\setlength{\tabcolsep}{4pt}
\begin{adjustbox}{max width=\linewidth}
\begin{tabular}{lrrrrrrrrr}
\toprule
\textbf{Experiment} & \textbf{Scope} & \textbf{Return \ensuremath{\uparrow}} & \textbf{CAGR \ensuremath{\uparrow}} & \textbf{Sharpe \ensuremath{\uparrow}} & \textbf{Sortino \ensuremath{\uparrow}} & \textbf{MDD \ensuremath{\downarrow}} & \textbf{Mean DD \ensuremath{\downarrow}} & \textbf{Turnover \ensuremath{\downarrow}} & \textbf{Return SD \ensuremath{\downarrow}} \\
\midrule
2020 & 48 & 139.252 & 13.754 & 1.080 & 1.538 & 18.316 & 3.474 & 10.949 & 22.620 \\
2020 & 51 & 147.077 & 14.278 & 1.107 & 1.584 & 18.432 & 3.510 & 10.652 & 26.622 \\
2025 & 48 & 43.901 & 23.216 & 1.757 & 2.639 & 8.961 & 2.119 & 11.053 & 5.302 \\
2025 & 51 & 43.343 & 22.934 & 1.753 & 2.645 & 8.785 & 2.055 & 10.586 & 6.352 \\
\bottomrule
\end{tabular}
\end{adjustbox}

\end{table}
\begin{table}[H]
\centering
\caption{Mean performance differences at the same similarity floor (51D $-$ 48D). Differences in percentage-valued metrics are in percentage points.}
\label{tab:D5}
\footnotesize
\setlength{\tabcolsep}{4pt}
\begin{adjustbox}{max width=\linewidth}
\begin{tabular}{lrrrrrrrr}
\toprule
\textbf{Experiment} & \textbf{Floor} & \textbf{Return \ensuremath{\uparrow}} & \textbf{CAGR \ensuremath{\uparrow}} & \textbf{Sharpe \ensuremath{\uparrow}} & \textbf{Sortino \ensuremath{\uparrow}} & \textbf{MDD \ensuremath{\downarrow}} & \textbf{Mean DD \ensuremath{\downarrow}} & \textbf{Turnover \ensuremath{\downarrow}} \\
\midrule
2020 & 80 & +8.339 & +0.561 & +0.028 & +0.048 & +0.137 & +0.020 & -0.314 \\
2020 & 85 & +7.312 & +0.488 & +0.026 & +0.043 & +0.096 & +0.051 & -0.278 \\
2025 & 80 & -0.120 & -0.070 & +0.011 & +0.033 & -0.215 & -0.090 & -0.525 \\
2025 & 85 & -0.995 & -0.495 & -0.018 & -0.020 & -0.136 & -0.037 & -0.409 \\
\bottomrule
\end{tabular}
\end{adjustbox}

\end{table}
\begin{table}[H]
\centering
\caption{Detailed paired-test results (1/3).}
\label{tab:D6}
\footnotesize
\setlength{\tabcolsep}{4pt}
\begin{adjustbox}{max width=\linewidth}
\begin{tabular}{lrrrrrrrr}
\toprule
\textbf{Comparison} & \textbf{Metric} & \textbf{\ensuremath{\Delta}} & \textbf{n+} & \textbf{dz} & \textbf{95\% CI} & \textbf{p} & \textbf{q45} & \textbf{pW} \\
\midrule
B\ensuremath{-}A & Return & +28.072 & 10 & 0.906 & [8.378, 47.766] & 0.00195 & 0.00732 & 0.00244 \\
 & Sharpe & +0.148 & 10 & 0.935 & [0.048, 0.249] & 0.00342 & 0.01099 & 0.00488 \\
 & Sortino & +0.202 & 9 & 0.866 & [0.054, 0.350] & 0.00732 & 0.01831 & 0.00928 \\
 & MDD & +0.616 & 9 & 0.262 & [-0.879, 2.111] & 0.37939 & 0.40649 & 0.33936 \\
 & Mean DD & +1.426 & 12 & 1.705 & [0.895, 1.958] & 0.00049 & 0.00732 & 0.00049 \\
C \ensuremath{-}A & Return & +15.499 & 10 & 0.664 & [0.672, 30.326] & 0.04297 & 0.06906 & 0.05225 \\
 & Sharpe & +0.072 & 8 & 0.485 & [-0.022, 0.167] & 0.12256 & 0.17235 & 0.15137 \\
 & Sortino & +0.094 & 8 & 0.409 & [-0.052, 0.241] & 0.18213 & 0.23919 & 0.23340 \\
 & MDD & -0.500 & 5 & -0.166 & [-2.415, 1.416] & 0.57129 & 0.57129 & 0.51855 \\
 & Mean DD & +0.425 & 7 & 0.401 & [-0.248, 1.098] & 0.18604 & 0.23919 & 0.20361 \\
C \ensuremath{-}B & Return & -12.573 & 3 & -0.355 & [-35.107, 9.961] & 0.24854 & 0.28455 & 0.17627 \\
 & Sharpe & -0.076 & 5 & -0.375 & [-0.204, 0.053] & 0.21582 & 0.25558 & 0.26611 \\
 & Sortino & -0.108 & 4 & -0.346 & [-0.305, 0.090] & 0.25293 & 0.28455 & 0.20361 \\
 & MDD & -1.116 & 5 & -0.396 & [-2.904, 0.672] & 0.19775 & 0.24719 & 0.30127 \\
 & Mean DD & -1.001 & 2 & -0.926 & [-1.689, -0.314] & 0.00684 & 0.01831 & 0.00684 \\
\bottomrule
\end{tabular}
\end{adjustbox}

\end{table}
\begin{table}[H]
\centering
\caption{Detailed paired-test results (2/3).}
\label{tab:D7}
\footnotesize
\setlength{\tabcolsep}{4pt}
\begin{adjustbox}{max width=\linewidth}
\begin{tabular}{lrrrrrrrr}
\toprule
\textbf{Comparison} & \textbf{Metric} & \textbf{\ensuremath{\Delta}} & \textbf{n+} & \textbf{dz} & \textbf{95\% CI} & \textbf{p} & \textbf{q45} & \textbf{pW} \\
\midrule
D\ensuremath{-}A & Return & +43.987 & 12 & 2.129 & [30.859, 57.115] & 0.00049 & 0.00732 & 0.00049 \\
 & Sharpe & +0.181 & 10 & 1.435 & [0.101, 0.261] & 0.00195 & 0.00732 & 0.00244 \\
 & Sortino & +0.250 & 10 & 1.354 & [0.133, 0.367] & 0.00195 & 0.00732 & 0.00244 \\
 & MDD & -1.143 & 3 & -0.490 & [-2.627, 0.341] & 0.12012 & 0.17235 & 0.12939 \\
 & Mean DD & +1.600 & 12 & 2.465 & [1.188, 2.013] & 0.00049 & 0.00732 & 0.00049 \\
D\ensuremath{-}B & Return & +15.915 & 8 & 0.575 & [-1.661, 33.491] & 0.07178 & 0.10767 & 0.10986 \\
 & Sharpe & +0.032 & 6 & 0.230 & [-0.057, 0.122] & 0.44043 & 0.46091 & 0.38037 \\
 & Sortino & +0.048 & 5 & 0.222 & [-0.089, 0.185] & 0.45361 & 0.46392 & 0.42383 \\
 & MDD & -1.759 & 3 & -0.678 & [-3.407, -0.112] & 0.04102 & 0.06906 & 0.05225 \\
 & Mean DD & +0.174 & 6 & 0.380 & [-0.117, 0.465] & 0.21338 & 0.25558 & 0.26611 \\
E\ensuremath{-}C & Return & +38.098 & 11 & 1.650 & [23.423, 52.772] & 0.00098 & 0.00732 & 0.00098 \\
 & Sharpe & +0.191 & 11 & 1.546 & [0.112, 0.269] & 0.00098 & 0.00732 & 0.00098 \\
 & Sortino & +0.280 & 11 & 1.475 & [0.160, 0.401] & 0.00146 & 0.00732 & 0.00146 \\
 & MDD & +1.537 & 9 & 0.676 & [0.092, 2.981] & 0.04150 & 0.06906 & 0.03418 \\
 & Mean DD & +0.681 & 11 & 1.148 & [0.304, 1.057] & 0.00293 & 0.01014 & 0.00488 \\
\bottomrule
\end{tabular}
\end{adjustbox}

\end{table}
\begin{table}[H]
\centering
\caption{Detailed paired-test results (3/3).}
\label{tab:D8}
\footnotesize
\setlength{\tabcolsep}{4pt}
\begin{adjustbox}{max width=\linewidth}
\begin{tabular}{lrrrrrrrr}
\toprule
\textbf{Comparison} & \textbf{Metric} & \textbf{\ensuremath{\Delta}} & \textbf{n+} & \textbf{dz} & \textbf{95\% CI} & \textbf{p} & \textbf{q45} & \textbf{pW} \\
\midrule
E\ensuremath{-}D & Return & +9.610 & 8 & 0.419 & [-4.948, 24.167] & 0.17285 & 0.23571 & 0.20361 \\
 & Sharpe & +0.083 & 10 & 0.711 & [0.009, 0.156] & 0.01807 & 0.03871 & 0.01221 \\
 & Sortino & +0.125 & 10 & 0.698 & [0.011, 0.239] & 0.02588 & 0.05063 & 0.03418 \\
 & MDD & +2.180 & 11 & 1.003 & [0.799, 3.562] & 0.00439 & 0.01318 & 0.00488 \\
 & Mean DD & -0.495 & 4 & -0.663 & [-0.969, -0.021] & 0.03271 & 0.06134 & 0.03418 \\
(E \ensuremath{-} C) \ensuremath{-} (D \ensuremath{-} B) & Return & +22.183 & 9 & 0.611 & [-0.903, 45.268] & 0.05713 & 0.08865 & 0.07715 \\
 & Sharpe & +0.158 & 10 & 0.816 & [0.035, 0.282] & 0.01758 & 0.03871 & 0.02100 \\
 & Sortino & +0.232 & 10 & 0.790 & [0.045, 0.419] & 0.02051 & 0.04195 & 0.02686 \\
 & MDD & +3.296 & 11 & 0.923 & [1.026, 5.566] & 0.00928 & 0.02197 & 0.00684 \\
 & Mean DD & +0.506 & 8 & 0.704 & [0.049, 0.964] & 0.03760 & 0.06768 & 0.05225 \\
E\ensuremath{-}A & Return & +53.597 & 11 & 1.761 & [34.258, 72.936] & 0.00098 & 0.00732 & 0.00098 \\
 & Sharpe & +0.263 & 11 & 1.548 & [0.155, 0.371] & 0.00146 & 0.00732 & 0.00146 \\
 & Sortino & +0.375 & 11 & 1.460 & [0.212, 0.538] & 0.00146 & 0.00732 & 0.00146 \\
 & MDD & +1.037 & 8 & 0.287 & [-1.261, 3.335] & 0.34180 & 0.37514 & 0.42383 \\
 & Mean DD & +1.105 & 9 & 0.988 & [0.395, 1.816] & 0.00732 & 0.01831 & 0.01611 \\
\bottomrule
\end{tabular}
\end{adjustbox}

\end{table}
\input{tables/table_D9}
\clearpage
\section{Additional Reference-State Diagnostics}
\setcounter{table}{0}\setcounter{figure}{0}

\input{tables/table_8_full}
\input{tables/table_E1}
The final 20 trading days lack subsequent 20-day returns (approximately 1\% of each quintile). The positive- and negative-gain fractions exclude these gains from their numerators; no observed gain equals zero.

\begin{figure}[H]\centering
\includegraphics[width=.95\linewidth,height=.64\textheight,keepaspectratio]{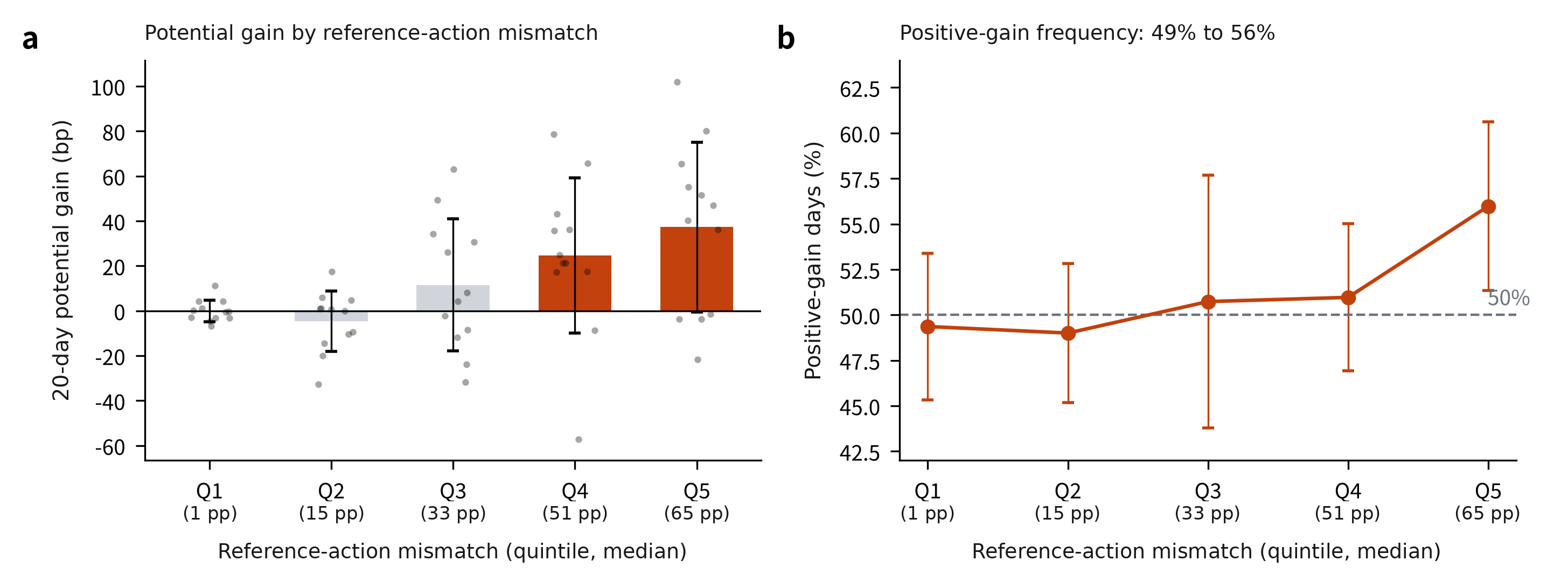}
\caption{Potential gains by extrapolation proxy (S80-51). (a) Twenty-day gains from substitution by quintile of the proxy. Bars denote seed means, error bars denote cross-seed standard deviations, and dots denote individual seeds. (b) Fraction of positive-gain days in each quintile.}\label{fig:E2}\end{figure}

\input{tables/table_E3}
Note: The percentile is the fraction of all training dates (2007-07-05--2019-12-30) closer to the current state than the selected reference; lower is more similar. Asset-path distances use RMSE of 60-day cumulative returns for SPY, SHY, and GLD. Macroeconomic path distances use RMSE of 60-day changes in 19 indicators scaled by training-set standard deviations.

\begin{figure}[H]\centering
\includegraphics[width=.95\linewidth,height=.64\textheight,keepaspectratio]{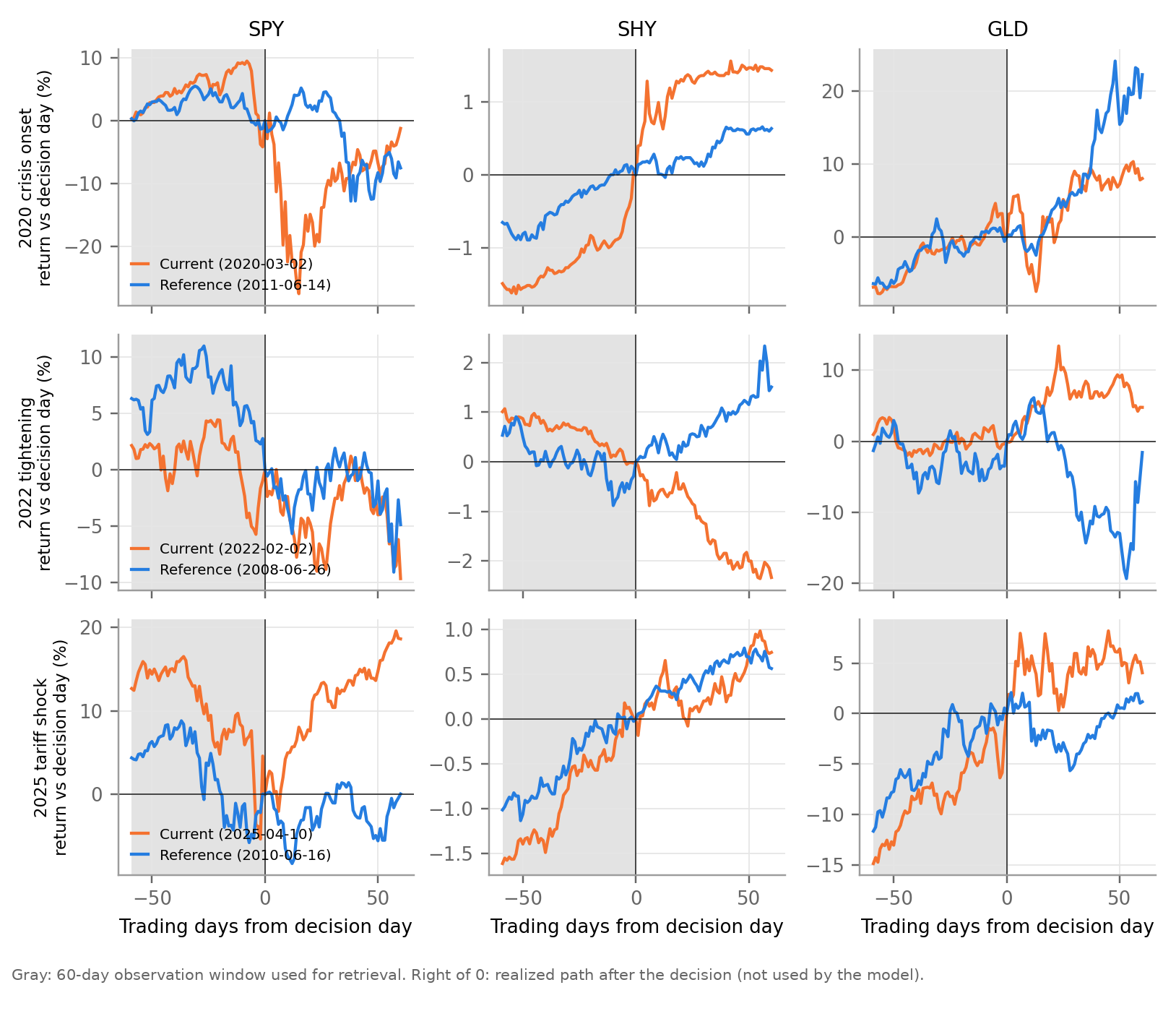}
\caption{Current and reference paths on representative dates from Table~\ref{tab:10}. Gray shading marks the 60-day observation window used for retrieval. The paths to the right of zero are realized after the decision date and are not used as model inputs.}\label{fig:E5}\end{figure}

\begingroup\small\begin{thebibliography}{99}
\bibitem{ref1} R. Kirk, A. Zhang, E. Grefenstette, and T. Rocktäschel. A Survey of Zero-shot Generalisation in Deep Reinforcement Learning. JAIR, 76:201–264, 2023. doi:10.1613/jair.1.14174.
\bibitem{ref2} A. Vaswani et al. Attention Is All You Need. NeurIPS, 2017.
\bibitem{ref3} R. Hadsell, S. Chopra, and Y. LeCun. Dimensionality Reduction by Learning an Invariant Mapping. CVPR, 2006.
\bibitem{ref4} A. D. Chouakria and P. N. Nagabhushan. Adaptive dissimilarity index for measuring time series proximity. Advances in Data Analysis and Classification, 1:5–21, 2007. doi:10.1007/s11634-006-0004-6.
\bibitem{ref5} T. Haarnoja, A. Zhou, P. Abbeel, and S. Levine. Soft Actor-Critic: Off-Policy Maximum Entropy Deep Reinforcement Learning with a Stochastic Actor. ICML, PMLR 80:1861–1870, 2018.
\bibitem{ref6} A. Goyal et al. Retrieval-Augmented Reinforcement Learning. ICML, PMLR 162:7740–7765, 2022.
\bibitem{ref7} W. F. Sharpe. The Sharpe Ratio. Journal of Portfolio Management, 21(1):49–58, 1994.
\bibitem{ref8} F. A. Sortino and L. N. Price. Performance Measurement in a Downside Risk Framework. Journal of Investing, 3(3):59–64, 1994.
\bibitem{ref9} Y. Benjamini and Y. Hochberg. Controlling the False Discovery Rate: A Practical and Powerful Approach to Multiple Testing. Journal of the Royal Statistical Society: Series B, 57(1):289–300, 1995.
\bibitem{ref10} Z. Jiang, D. Xu, and J. Liang. A Deep Reinforcement Learning Framework for the Financial Portfolio Management Problem. arXiv preprint arXiv:1706.10059, 2017.
\bibitem{ref11} K. Xu, Y. Zhang, D. Ye, P. Zhao, and M. Tan. Relation-Aware Transformer for Portfolio Policy Learning. Proceedings of the Twenty-Ninth International Joint Conference on Artificial Intelligence, 2020.
\bibitem{ref12} Z. Wang et al. DeepTrader: A Deep Reinforcement Learning Approach for Risk-Return Balanced Portfolio Management with Market Conditions Embedding. Proceedings of the AAAI Conference on Artificial Intelligence, 2021.
\bibitem{ref13} H. Markowitz. Portfolio Selection. The Journal of Finance, 7(1):77–91, 1952.
\bibitem{ref14} J. Moody and M. Saffell. Learning to Trade via Direct Reinforcement. IEEE Transactions on Neural Networks, 12(4):875–889, 2001.
\bibitem{ref15} D. Yarats et al. Improving Sample Efficiency in Model-Free Reinforcement Learning from Images. Proceedings of the AAAI Conference on Artificial Intelligence, 2021.
\bibitem{ref16} M. Laskin, A. Srinivas, and P. Abbeel. CURL: Contrastive Unsupervised Representations for Reinforcement Learning. Proceedings of the 37th International Conference on Machine Learning, PMLR 119:5639–5650, 2020.
\bibitem{ref17} P. Humphreys et al. Large-Scale Retrieval for Reinforcement Learning. Advances in Neural Information Processing Systems, 35, 2022.
\bibitem{ref18} C. M. Bishop. Pattern Recognition and Machine Learning. Springer, 2006.
\bibitem{ref19} P. Vincent, H. Larochelle, Y. Bengio, and P.-A. Manzagol. Extracting and Composing Robust Features with Denoising Autoencoders. ICML, 2008, pp. 1096--1103. doi:10.1145/1390156.1390294.
\end{thebibliography}\endgroup
\end{document}